\documentclass[letterpaper]{article} %
\usepackage[preprint]{aaai2027}
\usepackage[hyphens]{url}  %
\usepackage{graphicx} %
\usepackage{natbib}  %
\usepackage{caption} %
\usepackage{booktabs}
\usepackage{amsmath}
\usepackage{amssymb}
\usepackage[table]{xcolor}
\usepackage{tabularx}
\usepackage{makecell}
\usepackage{multirow}
\usepackage{pifont}
\usepackage{algorithm}
\usepackage{algpseudocode}
\usepackage{tcolorbox}
\tcbuselibrary{breakable}
\usepackage{eso-pic}
\AddToShipoutPictureBG*{\AtPageUpperLeft{\raisebox{-1.22in}{\makebox[7.75in][r]{%
  \includegraphics[height=0.46in]{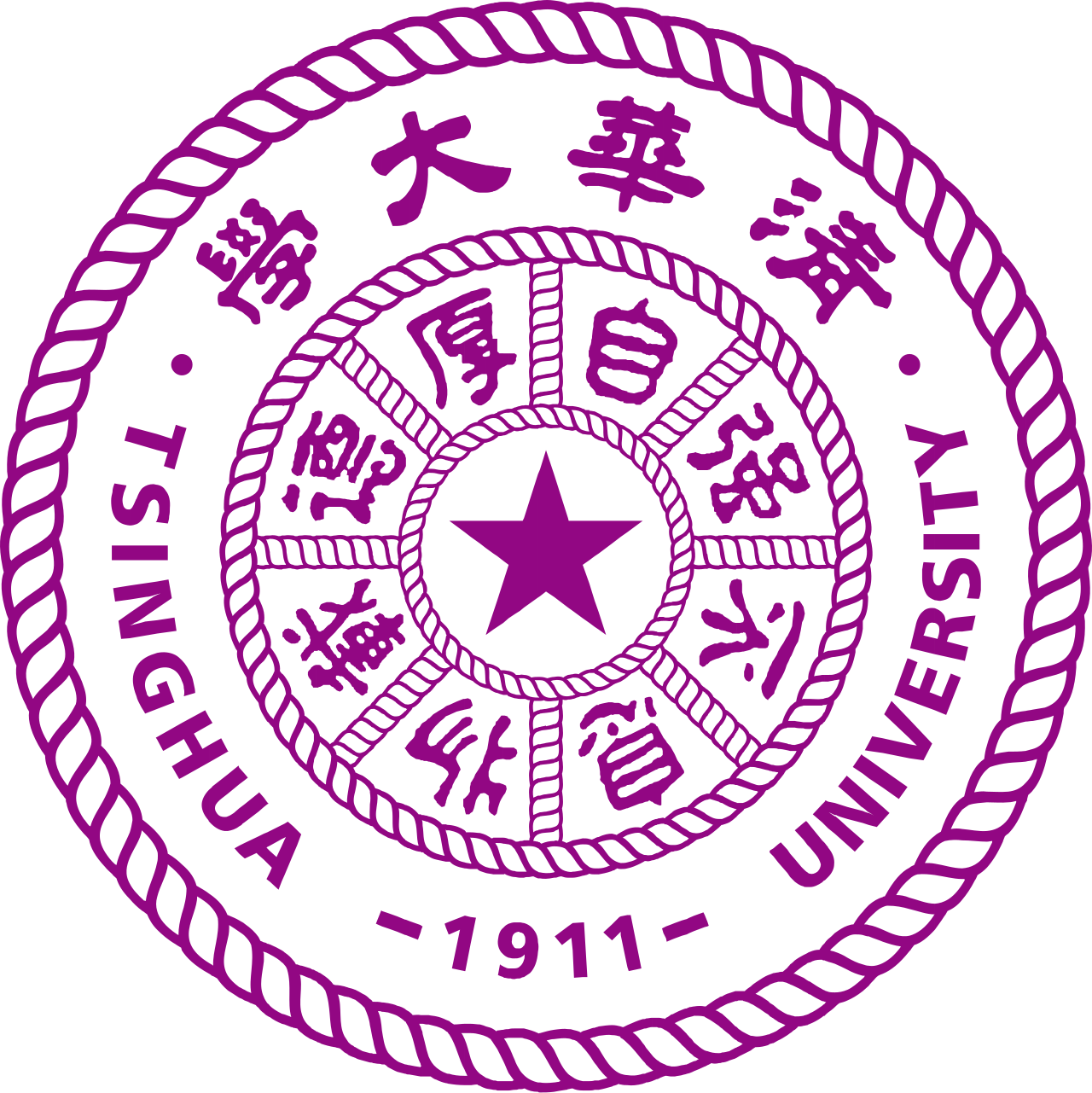}\hspace{0.14in}%
  \raisebox{0.12in}{\includegraphics[height=0.22in]{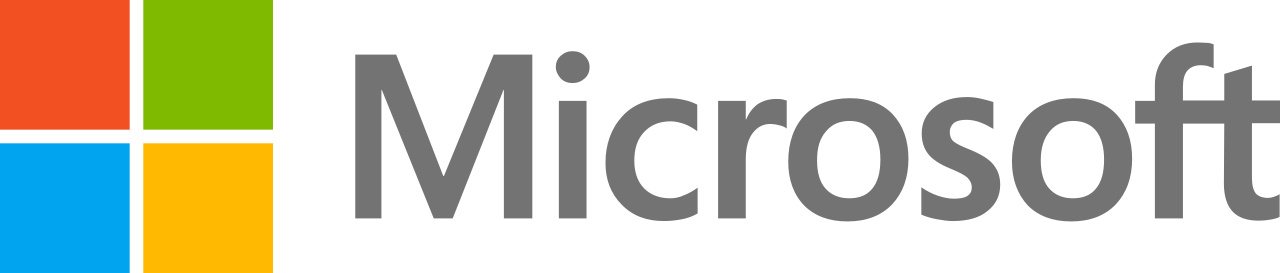}}}}}}

\definecolor{sectionblue}{RGB}{219,234,255}
\definecolor{sectiongray}{RGB}{241,238,236}

\newcommand{\md}{--}
\newcommand{\groupmain}[1]{%
  \rowcolor{sectiongray}\multicolumn{17}{c}{\textbf{#1}}\\
}
\newcommand{\drop}{\makebox[0.45em][r]{\textcolor{red!85!black}{$^{\downarrow}$}}}
\newcommand{\rtvgain}{\makebox[0.45em][r]{\textcolor{green!45!black}{$^{\uparrow}$}}}
\newcommand{\cmark}{\textcolor{green!55!black}{\ding{51}}}
\newcommand{\xmark}{\textcolor{red!70!black}{\ding{55}}}
\newcommand{\extref}[2]{#1}
\providecommand{\promptrole}[1]{\textbf{\textcolor{blue}{#1:}}}
\providecommand{\code}[1]{\texttt{#1}}
\newcommand{\datasetname}{\textsc{StrataStream}}

\title{StrataMem: Heterogeneous Memory Abstractions for\\ Efficient Streaming Video Reasoning}
\author{
    Xin Tang\textsuperscript{\rm 1,\rm 2},
    Lei Ji\textsuperscript{\rm 2}\corresponding,
    Xiao Liu\textsuperscript{\rm 2},
    Yeyun Gong\textsuperscript{\rm 2},
    Yuntao Wang\textsuperscript{\rm 1}\corresponding,
    Yuanchun Shi\textsuperscript{\rm 1}
}
\affiliations{
    \textsuperscript{\rm 1}Tsinghua University\\
    \textsuperscript{\rm 2}Microsoft Research Asia
}

\begin{document}
\maketitle

\begin{abstract}
Streaming video reasoning requires interpreting continuously arriving observations while maintaining access to relevant historical context under strict computation and memory constraints. Existing approaches typically rely on a single memory representation, leading to a fundamental tradeoff between efficiency and fidelity.
We present \textbf{StrataMem}, a heterogeneous memory framework for scalable streaming video reasoning. StrataMem addresses three key questions of memory-native reasoning: \textbf{when to memorize}, \textbf{what to memorize}, and \textbf{how to retrieve}.
First, a causal event segmentation module filters redundant frames and detects adaptive event boundaries for memory updates. Second, a heterogeneous memory abstraction module consolidates observations into complementary visual, textual, and retrieval-oriented memories. Third, a memory-native agent reasons over the constructed memory and retrieves relevant historical evidence on demand. To further strengthen memory construction and reasoning, we build \textsc{StrataStream}, a large-scale dataset containing dense memory-comprehension supervision and tool-use trajectory data. Extensive experiments across streaming video benchmarks show that StrataMem effectively balances efficiency and fidelity, enabling GPT-5.5 to achieve \textbf{state-of-the-art} performance with only 20\% of full-memory context tokens per query, while Qwen3-VL-8B trained on \textsc{StrataStream} improves +12.9 on OVO-Bench.
\end{abstract}

\section{Introduction}
Streaming video has emerged as a fundamental modality for real-world AI systems, including embodied agents, AR assistants, and interactive copilots. Unlike offline video understanding, streaming environments~\cite{qian2024streaming,niu2025ovo,zhang2026hermes} continuously receive observations, requiring models to reason over an ever-growing history while maintaining real-time responsiveness. This open-ended nature creates a core dilemma: information that appears irrelevant at the time of observation may later become critical for reasoning, yet repeatedly processing the entire visual stream is computationally prohibitive. Consequently, memory becomes a central bottleneck in streaming video reasoning: the system must continuously decide \emph{when to memorize} incoming observations, \emph{what to memorize}, and \emph{how to retrieve} relevant evidence when needed.

\begin{figure}[t]
    \centering
    \includegraphics[width=0.9\columnwidth]{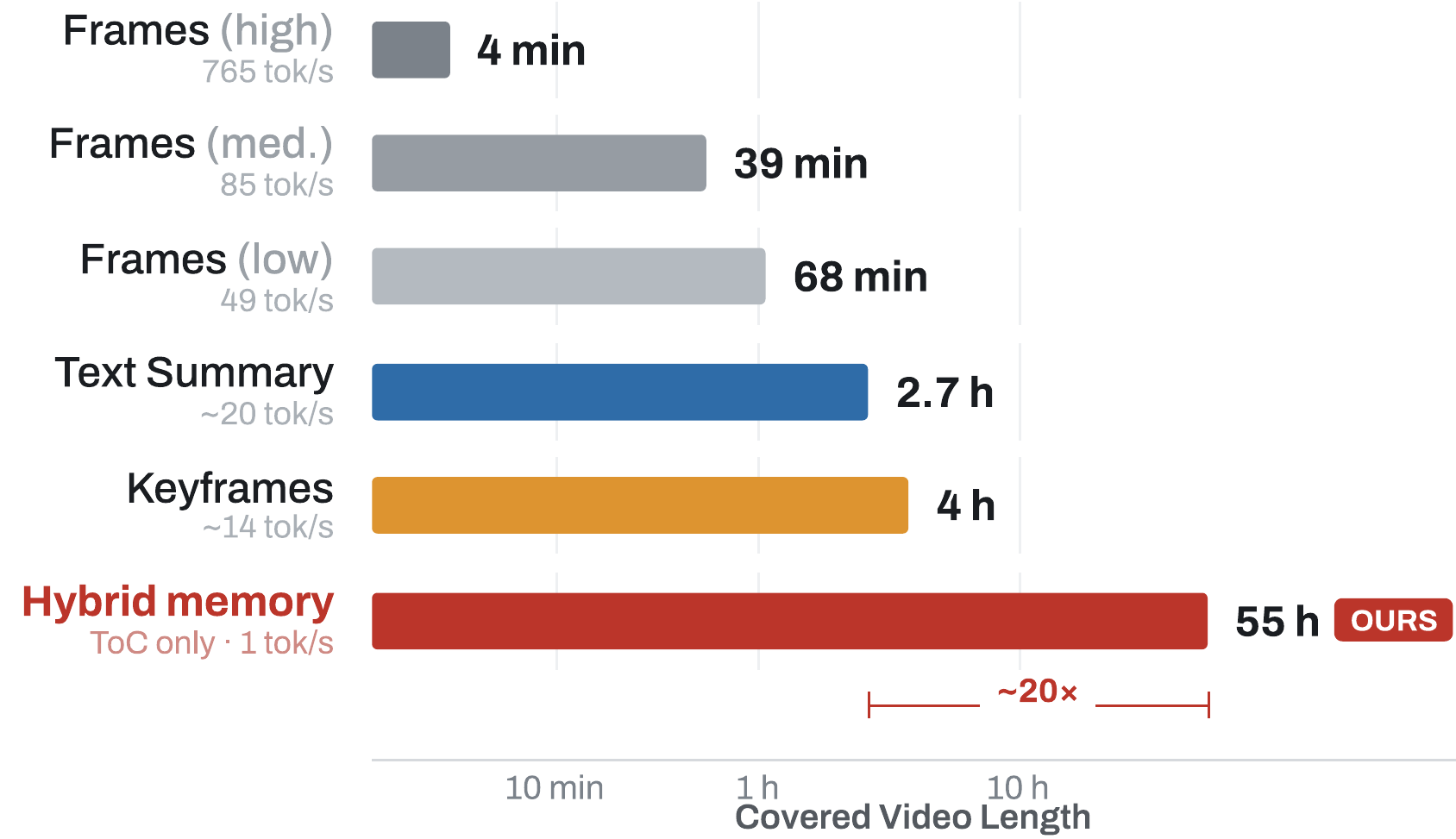}
    \caption{Covered video length under a 200K-token budget.}
    \label{fig:pilot-coverage}
\end{figure}

Existing approaches largely commit to a single memory representation. Visual memory
methods~\cite{wang2026streammeco,chen2026scaling} retain compressed features or latent states, which are efficient to store but make fine-grained evidence hard to recover. Text-based approaches~\cite{xie2026streamrag,ji2026homer} summarize observations into natural language, improving scalability yet discarding visual details that may later prove critical. In both cases, information lost during compression cannot be recovered by downstream retrieval,
leaving a persistent trade-off between memory fidelity and context efficiency.

\begin{figure}[t]
    \centering
    \includegraphics[width=\columnwidth]{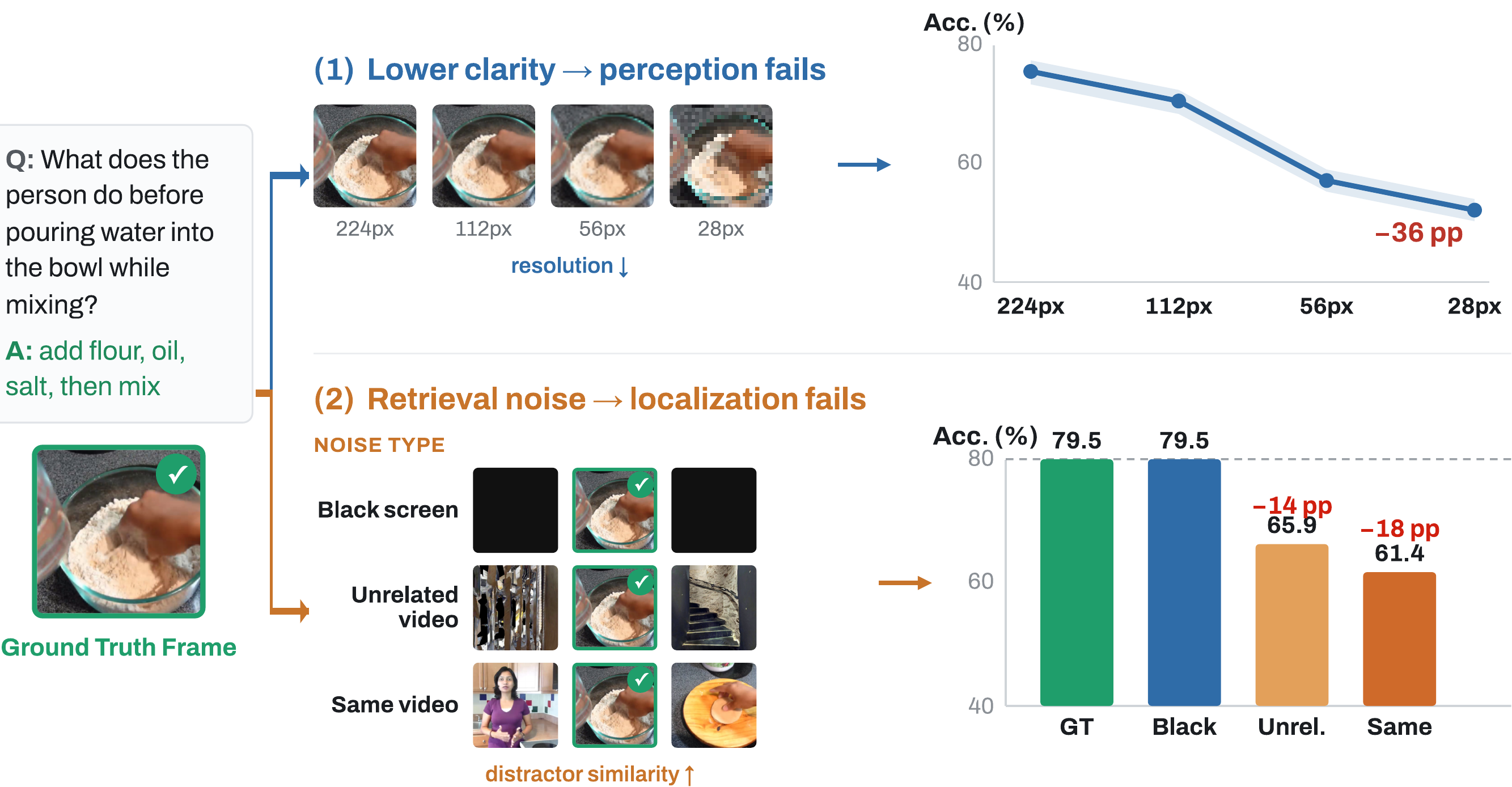}
    \caption{Pilot study ($N{=}50$, OVO-Bench, Qwen3-VL-8B) on two degradation axes.
    (1) \textit{Clarity}: reducing retrieved-frame resolution.
    (2) \textit{Retrieval noise}: adding similar distractors alongside the human-verified ground-truth frame.}
    \label{fig:pilot-degradation}
\end{figure}

Motivated by how human memory distills experiences into multiple complementary abstractions, we argue that the core challenge of streaming video reasoning is not storage but abstraction, and validate this with two pilot studies. Figure~\ref{fig:pilot-coverage} shows that under a fixed 200K-token budget, high-resolution frames cover only minutes of video while summaries scale to hours---no single representation simultaneously provides efficient coverage and rich evidence. Figure~\ref{fig:pilot-degradation} reveals two further constraints: degrading retrieved-frame resolution from 224px to 28px drops accuracy by 36 points, confirming that abstractions must preserve access to original visual evidence; and introducing same-video distractors alongside the ground-truth frame causes an 18-point drop, showing that retrieving the right memory matters more than storing more memories.

Guided by these findings, we propose \textbf{StrataMem}, a memory-centric framework for streaming video reasoning organized around two complementary stages. First, a \textit{memory construction} stage incrementally segments the incoming stream via adaptive visual-change detection, producing heterogeneous memory for each event: visual keyframes, textual summaries, and embedding indices, while preserving a retrieval pathway back to the original video segments. Second, a \textit{memory retrieval} stage reasons over a sliding window of recent frames and retrieves relevant historical evidence on demand via memory-native tools (\texttt{recall}, \texttt{observe}), so that the system accesses fine-grained details from arbitrarily long histories without maintaining the full context in memory. To strengthen both capabilities, we construct \textsc{StrataStream}, a large-scale dataset containing 351K query-time QA instances and 59K tool-use trajectories distilled from a frontier model. Across multiple benchmarks, StrataMem consistently improves performance under both training-free and fine-tuning settings while requiring substantially lower token cost.

Our contributions are summarized as follows:
\begin{itemize}
\item \textbf{Heterogeneous streaming memory architecture.}
We introduce a memory construction pipeline that incrementally segments the incoming stream via adaptive visual-change detection and organizes each event into heterogeneous memory while preserving a retrieval pathway back to the original video segments.

\item \textbf{Memory-native agent with on-demand retrieval.}
We design an agentic memory framework where the agent reasons over a sliding window of current frames and retrieves relevant historical evidence on demand, achieving state-of-the-art results on streaming video benchmarks at an efficient token cost level.

\item \textbf{\textsc{StrataStream}: a memory-oriented dataset.}
We construct \textsc{StrataStream}, a large-scale dataset containing 351K query-time QA instances and 59K tool-use trajectories distilled from a frontier model. Fine-tuning an open-source VLM on this dataset yields significant improvements, which benefits streaming video understanding.
\end{itemize}

\section{Related Work}
\paragraph{Streaming Memory.}
Memory is a key mechanism for scaling streaming video understanding beyond fixed context windows.
Existing approaches manage growing streams through KV-cache compression
\cite{yang2025streammem,kim2025infinipot,ning2025livevlm,xu2025streamingvlm},
visual token pruning
\cite{zeng2025streamforest,yao2025timechat,huang2025online,chen2025streamingtom},
and external feature or memory banks
\cite{zhang2024flash,wang2025streambridge,wang2026streammeco}.
Closest to our work, OASIS~\cite{liang2026oasis} also combines frames, summaries, and embeddings, but organizes memory over fixed windows and retrieves once per query, while StreamRAG~\cite{xie2026streamrag} stores captions only and gates retrieval with a hand-crafted one-shot rule.
In contrast, StrataMem writes each adaptively closed event once into co-indexed keyframes, event records, and embeddings, and lets the agent decide at every round whether to recall, observe, or answer.

\paragraph{Video Agents.}
Recent works integrate retrieval, planning, and tool use into video reasoning pipelines
\cite{jin2025videomem,yang2025streamagent,zhang2025deep}.
M3-Agent~\cite{long2025seeing} organizes episodic and semantic memories for iterative reasoning, Homer~\cite{ji2026homer} and MemDreamer~\cite{chen2026memdreamer} employ hierarchical memories with multi-step retrieval, and WorldMM~\cite{yeo2026worldmm} builds multi-scale episodic, semantic, and visual memories offline over the whole video.
These methods focus on how stored memories are accessed, often assuming offline access to the full video.
In contrast, our memory-native agent operates causally over heterogeneous memory abstractions, verifies retrieved records against pixels, and can be distilled into an open model through \textsc{StrataStream}.

In summary, existing work primarily studies either memory retention or memory retrieval.
Our work introduces a complementary perspective: when and at what abstraction level streaming observations should be transformed into memory, leading to StrataMem, a heterogeneous memory substrate for streaming video reasoning.

\begin{figure*}[t]
    \centering
    \includegraphics[width=0.92\textwidth]{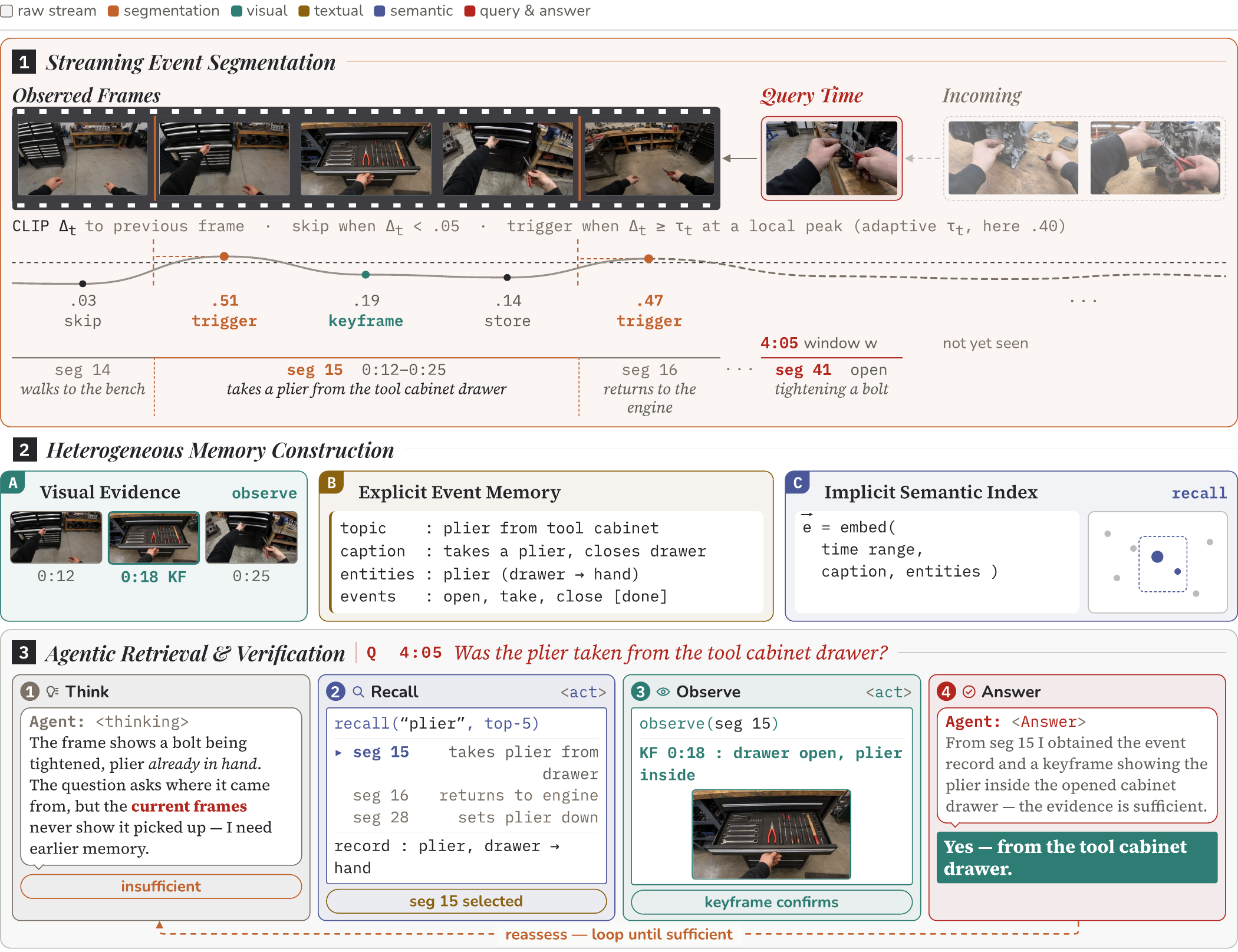}
    \caption{\textbf{Overview of \textsc{StrataMem}.} (1) The stream is segmented
    online where the CLIP distance $\Delta_t$ peaks above an adaptive threshold
    $\tau_t$; only closed segments enter memory. (2) Each closed segment is
    written once into three co-indexed stores: keyframe pixels, a structured event
    record, and a segment embedding. (3) Seeing only the live window, the agent
    recalls candidate segments, reads the selected record, verifies it against the
    keyframe, and answers.}
    \label{fig:framework}
\end{figure*}

\section{Methodology}
As illustrated in Figure~\ref{fig:framework}, StrataMem operates in two decoupled stages spanning three components: streaming event segmentation, heterogeneous memory construction, and memory-native agent reasoning that retrieves and verifies evidence on demand at query time.

\subsection{Streaming Event Detection}
Streaming video arrives frame-by-frame without access to future context, making global clustering infeasible and fixed-length windowing boundary-blind and redundant. We introduce a lightweight, causal segmentation module that organizes the incoming stream into coherent events by combining low-level redundancy filtering with adaptive boundary detection.

\paragraph{Adaptive Redundancy-based Segmentation.}
Given an incoming frame stream $\{x_t\}_{t=1}^{T}$, we extract $\ell_2$-normalized
embeddings $\tilde{\mathbf{v}}_t$ from a pretrained visual encoder $\phi$ and quantify temporal redundancy by the cosine distance between consecutive frames:
\begin{equation}
\tilde{\mathbf{v}}_t =
\frac{\phi(x_t)}{\|\phi(x_t)\|_2},
\qquad
\Delta_t =
1 - \langle \tilde{\mathbf{v}}_t,\, \tilde{\mathbf{v}}_{t-1} \rangle.
\end{equation}
Each frame is classified into one of three actions:
\begin{equation}
a_t =
\begin{cases}
\texttt{skip},    & \Delta_t < \tau_{\mathrm{low}}, \\
\texttt{trigger}, & \Delta_t \ge \tau_t
                    \ \text{and}\ \Delta_t > \Delta_{t-1}, \\
\texttt{store},   & \text{otherwise},
\end{cases}
\label{eq:action}
\end{equation}
where $\tau_{\mathrm{low}}$ is a fixed threshold that filters near-duplicate frames, and $\tau_t$ is an adaptive threshold estimated from a rolling window of the $M$ most recent distances:
\begin{equation}
\tau_t =
\max\!\left(
  \tau_{\mathrm{min}},\;
  Q_p\!\bigl(\{\Delta_{t-M}, \ldots, \Delta_{t-1}\}\bigr)
\right),
\end{equation}
where $Q_p$ denotes the $p$-th quantile and $\tau_{\mathrm{min}}$ is a fixed
floor. A \texttt{trigger} closes the current segment and opens a new one. The adaptive threshold makes segmentation robust to videos with naturally high motion, while the local-maximum condition ($\Delta_t > \Delta_{t-1}$) prevents a burst of visual changes from producing excessive cuts: a frame that exceeds $\tau_t$ without being a local maximum is simply stored.

\paragraph{Diversified Key-Frame Selection.}
For each event segment $\mathcal{S}_i$, we retain its boundary frames and select up to $m_i$ additional keyframes (scaled by segment duration) from non-filtered interior frames with the largest CLIP distances:
\begin{equation}
\mathcal{K}_i =
\mathcal{B}_i \;\cup\;
\operatorname{Top}_{m_i}^{\Delta_t}
\bigl(\{x_t \in \mathcal{S}_i \setminus \mathcal{B}_i \mid
       a_t \neq \texttt{skip}\}\bigr),
\end{equation}
where $\mathcal{B}_i$ denotes the boundary frames of segment $\mathcal{S}_i$. This preserves the transition context at segment edges while favoring interior
frames that introduce the most semantic change within the event.

\subsection{Heterogeneous Memory Construction}
For each closed segment $\mathcal{S}_i$, we construct a memory unit $\mathcal{M}_i$ from its selected keyframes $\mathcal{K}_i$:
\begin{equation}
\mathcal{M}_i =
\left(
\mathcal{V}_i,\;
\mathcal{T}_i,\;
\mathcal{E}_i
\right),
\end{equation}
where $\mathcal{V}_i$ denotes explicit visual memory, $\mathcal{T}_i$ explicit event memory, and $\mathcal{E}_i$ implicit semantic memory. The explicit stores preserve faithful evidence; the implicit store provides an efficient retrieval interface over past events.
Memory is written causally: a segment is captioned, embedded, and stored only after a \texttt{trigger} closes it, asynchronously to the live stream. The currently open segment is never in memory and reaches the agent only through the live window of recent frames, so no future information can leak into retrieval.

\paragraph{Explicit Visual Memory.}
$\mathcal{V}_i$ stores the selected keyframes $\mathcal{K}_i$, letting the agent
revisit raw visual evidence when text alone is insufficient.

\paragraph{Explicit Event Memory.}
$\mathcal{T}_i$ organizes each event into a structured record generated from the keyframes $\mathcal{K}_i$. The record contains four fields: a \emph{topic} giving a brief title, a \emph{caption} describing details in natural language, an \emph{entity list} tracking objects and their state transitions (e.g., \texttt{plier drawer\,$\to$\,hand}), and an \emph{event sequence} enumerating atomic actions with completion markers, letting the agent locate relevant facts without re-reading frames.

\paragraph{Implicit Semantic Memory.}
$\mathcal{E}_i$ indexes each event by a dense text embedding of its record. It is not inspected by the agent directly but provides an associative access path for semantic search by question, entity, or temporal context.

\subsection{Memory-Native Agent Reasoning}
A user query may refer to the current scene, to past events, or to relations across time. Rather than injecting full visual history, the
agent decides what to retrieve and when to stop.

\paragraph{Sufficiency-aware Agent Loop.}
The agent is first grounded with a sliding window of recent frames as a live anchor for the ongoing scene, and reasons in an iterative loop. At round $r$, the agent maintains accumulated evidence $\mathcal{C}_q^{(r)}$ for query $q$ and selects the next action:
\begin{equation}
u_r \sim
\pi_\theta
\!\left(
  \cdot \mid
  q,\,
  \mathcal{C}_q^{(r)},\,
  \mathcal{M}^{\mathrm{sem}}
\right),
\end{equation}
where $\mathcal{M}^{\mathrm{sem}}$ exposes a lightweight resident table of contents (segment timestamps and topics) alongside retrieval tools over the memory space. The action can retrieve additional evidence, inspect a specific memory item, or terminate with an answer. After each round, the agent judges whether the evidence suffices and otherwise continues, for at most five tool rounds, so reasoning depth follows query difficulty rather than a fixed context budget.

\paragraph{Memory-Native Tools.}
\begin{itemize}
\item \textbf{\texttt{recall}$(query, \text{top-}K)$} operates over implicit
semantic memory. Given a sub-query, it computes embedding similarity against all segment-level embeddings and returns the top-$K$ matches ($K{=}5$ by default). Each result includes the full event memory $\mathcal{T}_i$---structured summary, entity states, and event sequence---so the agent can reason over retrieved content without an additional tool call.

\item \textbf{\texttt{observe}$(seg_j)$} operates over the explicit visual
memory. Given a segment identifier $seg_j$ (typically from a prior
\texttt{recall}), it returns the keyframes $\mathcal{K}_j$ as
visual context for the next round. This closes the loop between
textual recall and visual verification: when the agent judges that the
structured record alone is insufficient, it can revisit the original visual
evidence.
\end{itemize}

\section{\textsc{StrataStream}}
\label{sec:dataset}

\begin{table}[t]
\centering
\small
\setlength{\tabcolsep}{2.5pt}
\begin{tabular}{@{}l l r@{}}
\toprule
\textbf{Layer} & \textbf{Streaming layout} & \textbf{Size} \\
\midrule
\multicolumn{3}{@{}l}{\textit{Layer I: Event Memory Substrate}}\\
\hspace{0.5em}Event records
  & $\text{Video} \to \text{seg}_{1:n} \to \text{Mem}$
  & \makecell[r]{2.1M seg /\\193K vid} \\
\midrule
\multicolumn{3}{@{}l}{\textit{Layer II: Query-Time QA}}\\
\hspace{0.5em}Frame-answerable
  & Evidence $\in$ [Frame]
  & 204K \\
\hspace{0.5em}Memory-required
  & Evidence $\in \text{Mem}_{1:t}$
  & 119K \\
\hspace{0.5em}Unanswerable
  & Evidence $\in$ Future (unseen)
  & 28K \\
\midrule
\multicolumn{3}{@{}l}{\textit{Layer III: Tool Trajectories}}\\
\hspace{0.5em}Agent rollouts
  & ToC, Frame, Q $\to$ tool calls
  & 59K \\
\bottomrule
\end{tabular}
\caption{Overview of \textsc{StrataStream}. The query arrives after
event $\text{seg}_t$; segments $\text{seg}_{t+1},\dots$ are unobserved.
Layer~I provides the memory substrate from which Layers~II and~III
are derived.}
\label{tab:strata-overview}
\end{table}

In streaming scenarios, a question arrives at a specific moment of an evolving stream: the relevant evidence may lie in the current observation, in past events beyond the visible window, or may not have occurred yet. Existing video-QA datasets assume offline access to the
entire video and lack this query-point structure. We therefore introduce \textsc{StrataStream}, a large-scale dataset that makes the streaming constraint explicit across three progressive layers
(Table~\ref{tab:strata-overview}): 2.1M structured event records over 193K videos, 351K query-time QA instances, and 59K memory-native tool trajectories.\extref{ To form the event-memory substrate, source videos are segmented into events and annotated statelessly by a strong VLM with a one-line ToC entry, detailed descriptions, and atomic event states (Appendix~\ref{app:strata}).}{ Construction details are given in the extended version.}
\begin{table*}[t]
\centering
\small
\setlength{\tabcolsep}{0.18mm}
\begin{tabularx}{\textwidth}{
  @{}
  >{\raggedright\arraybackslash}p{2.05in}
  |
  *{7}{>{\centering\arraybackslash}X}
  |
  *{4}{>{\centering\arraybackslash}X}
  |
  *{4}{>{\centering\arraybackslash}X}
  |
  >{\centering\arraybackslash}p{0.40in}
  @{}
}
\toprule

\multirow{2}{*}{\textbf{Method}} &
\multicolumn{7}{c|}{\textbf{Real-Time Visual Perception}} &
\multicolumn{4}{c|}{
  \makecell{\textbf{Backward Tracing}}
} &
\multicolumn{4}{c|}{
  \makecell{\textbf{Forward}}
} &
\multirow{2}{*}{
  \makecell{\textbf{AVG.}}
} \\

\cmidrule(lr){2-8}
\cmidrule(lr){9-12}
\cmidrule(lr){13-16}

& OCR
& ACR
& ATR
& STU
& FPD
& OJR
& \textit{AVG.}
& EPM
& ASI
& HLD
& \textit{AVG.}
& REC
& SSR
& CRR
& \textit{AVG.}
& \\

\midrule
\groupmain{Reference}

Human
& 94.0 & 92.6 & 94.8 & 92.7 & 91.1 & 94.0 & 93.2
& 92.6 & 93.0 & 91.4 & 92.3
& 95.5 & 89.7 & 93.6 & 92.9
& 92.8 \\

\midrule
\groupmain{Closed-Source Models}

Gemini 1.5 Pro~\cite{team2024gemini}
& 85.9 & 67.0 & 79.3 & 58.4 & 63.4 & 62.0 & 69.3
& 58.6 & 76.4 & 52.6 & 62.5
& 35.5 & \textbf{74.2} & 61.7 & 57.2
& 63.0 \\

GPT-4o~\cite{hurst2024gpt}
& 69.8 & 64.2 & 71.6 & 51.1 & 70.3 & 59.8 & 64.5
& 57.9 & 75.7 & 48.7 & 60.8
& 27.6 & 73.2 & 59.4 & 53.4
& 59.5 \\

o4-mini
& 60.4 & 64.2 & 69.8 & 52.8 & 68.3 & 59.2 & 62.5
& 59.6 & 82.4 & 45.7 & 62.6
& 39.4 & 62.0 & 45.0 & 48.8
& 57.9 \\

GPT-5.5
& 71.8 & 77.1 & 69.8 & 65.2 & 73.3 & 63.0 & 70.0
& 60.6 & \textbf{87.8} & 24.9 & 57.8
& \textbf{53.2} & 73.8 & 57.9 & \textbf{61.6}
& 63.1 \\

\midrule
\groupmain{Open-Source Models (Online)}

StreamBridge (Qwen2-VL-7B)
& 65.1 & 64.2 & 64.7 & 46.6 & 74.3 & 65.2 & 63.4
& 55.6 & 60.1 & 62.9 & 59.5
& 22.1 & 61.1 & 49.6 & 44.3
& 55.7 \\

\hspace{1em}+ Stream-IT finetune
& 84.6 & 71.6 & 74.1 & 49.4 & 75.3 & 72.8 & 71.3
& \textbf{67.7} & 57.4 & 79.0 & 68.1
& 19.2 & 64.3 & 61.7 & 48.4
& 62.6 \\

StreamBridge (LLaVA-OV)
& 58.4 & 59.6 & 69.8 & 44.4 & 76.2 & 61.4 & 61.6
& 53.9 & 54.7 & 30.6 & 46.4
& 14.4 & 51.2 & 43.3 & 36.3
& 48.1 \\

\hspace{1em}+ Stream-IT finetune
& 74.5 & 77.1 & 70.7 & 54.5 & 73.3 & 69.6 & 69.9
& 66.7 & 61.5 & 85.5 & 71.2
& 17.8 & 66.1 & 61.7 & 48.5
& 63.2 \\

StreamForest~\cite{zeng2025streamforest}
& \md & \md & \md & \md & \md & \md & \md
& \md & \md & \md & \md
& \md & \md & \md & \md
& 55.6 \\

video-SALMONN S~\cite{sun2025videosalmonns}
& \md & \md & \md & \md & \md & \md & 63.8
& \md & \md & \md & 43.4
& \md & \md & \md & 53.6
& 53.6 \\

Dispider~\cite{qian2025dispider}
& 57.7 & 49.5 & 62.1 & 44.9 & 61.4 & 51.6 & 54.6
& 48.5 & 55.4 & 4.3 & 36.1
& 18.1 & 37.4 & 48.8 & 34.7
& 41.8 \\

Flash-VStream~\cite{zhang2024flash}
& 24.2 & 29.4 & 28.5 & 33.7 & 25.7 & 28.8 & 28.4
& 39.1 & 37.2 & 5.9 & 27.4
& 8.0 & 67.3 & 60.0 & 45.1
& 33.6 \\

VideoLLM-Online~\cite{chen2024videollmonline}
& 8.1 & 23.9 & 12.1 & 14.0 & 45.5 & 21.2 & 20.8
& 22.2 & 18.8 & 12.2 & 17.7
& \md & \md & \md & \md
& \md \\

\midrule
\groupmain{Open-Source Models (Offline)}

Qwen2-VL-72B~\cite{wang2024qwen2}
& 65.8 & 60.6 & 69.8 & 51.7 & 69.3 & 54.4 & 61.9
& 52.5 & 60.8 & 57.5 & 57.0
& 38.8 & 64.1 & 45.0 & 49.3
& 56.3 \\

LLaVA-Video-7B~\cite{zhang2024llavavideo}
& 69.1 & 58.7 & 68.8 & 49.4 & 74.3 & 59.8 & 63.5
& 56.2 & 57.4 & 7.5 & 40.4
& 34.1 & 70.0 & 60.4 & 54.8
& 52.9 \\

LLaVA-OV-7B~\cite{li2024llava}
& 66.4 & 57.8 & 73.3 & 53.4 & 71.3 & 62.0 & 64.0
& 54.2 & 55.4 & 21.5 & 43.7
& 25.6 & 67.1 & 58.8 & 50.5
& 52.7 \\

Qwen2-VL-7B~\cite{wang2024qwen2}
& 60.4 & 50.5 & 56.0 & 47.2 & 66.3 & 55.4 & 56.0
& 47.8 & 35.5 & 56.1 & 46.5
& 31.7 & 65.8 & 48.8 & 48.7
& 50.4 \\

InternVL-V2-8B~\cite{chen2023internvl}
& 67.1 & 60.6 & 63.8 & 46.1 & 68.3 & 56.5 & 60.4
& 48.2 & 57.4 & 24.7 & 43.4
& 26.5 & 59.1 & 54.1 & 46.6
& 50.2 \\

\midrule
\groupmain{StrataMem -- Our Streaming Video Agent}

\rowcolor{sectionblue}
StrataMem (GPT-4o)
& 90.6 & 84.4 & 80.0 & 66.3 & 73.3 & 80.2 & 79.1
& 64.4 & 68.0 & 71.4 & 67.9
& 24.7 & 60.5 & 48.2 & 44.5
& 63.8 \\

\rowcolor{sectionblue}
StrataMem (o4-mini)
& 91.9 & 81.0 & 83.0 & 71.0 & 72.3 & 84.4 & 80.6
& 66.7 & 82.3 & 73.2 & \textbf{74.1}
& 20.3 & 60.1 & 56.4 & 45.6
& 66.8 \\

\rowcolor{sectionblue}
StrataMem (GPT-5.5)
& \textbf{94.0} & \textbf{93.6} & \textbf{86.2}
& \textbf{82.0} & \textbf{77.2} & \textbf{85.3}
& \textbf{86.4}
& 67.3 & 81.1 & 54.3 & 67.6
& 21.6 & 73.3 & \textbf{75.8} & 56.9
& \textbf{70.3} \\

\midrule

Qwen3-VL-8B (base)
& 60.4 & 63.3 & 67.2 & 54.5 & 75.2 & 54.3 & 62.5
& 53.5 & 63.5 & 29.6 & 48.9
& 35.4 & 62.2 & 45.0 & 47.5
& 53.0 \\

\rowcolor{sectionblue}
\hspace{0.4em}$+$ \textbf{StrataMem} (Memory Framework)
& 71.1
& 70.6
& 70.7
& 51.1\drop
& 65.3\drop
& 66.3
& 65.9
& 33.3\drop
& 41.2\drop
& 85.5
& 53.3
& 9.5\drop
& 66.6
& 44.6\drop
& 40.2
& 53.1 \\

\rowcolor{sectionblue}
\hspace{0.4em}$+$ \textsc{StrataStream} (Fine-tuned)
& 93.3\rtvgain
& 83.5\rtvgain
& 81.0\rtvgain
& 66.9\rtvgain
& \textbf{77.2}\rtvgain
& 82.1\rtvgain
& 80.7\rtvgain
& 58.6\rtvgain
& 59.5\drop
& \textbf{97.3}\rtvgain
& 71.8\rtvgain
& 10.0\drop
& 70.7\rtvgain
& 55.4\rtvgain
& 45.4\drop
& 65.9\rtvgain \\

\bottomrule
\end{tabularx}

\caption{
  Comprehensive results on
  \textbf{OVO-Bench}~\cite{niu2025ovo}. StreamBridge results are from \citet{wang2025streambridge}.
}
\label{tab:ovo-main-results}
\end{table*}

\paragraph{Query-Time QA.}
We construct multiple-choice and free-text QA instances across four task types, covering event-centric QA, temporal grounding, grounded QA, and sequential-step reasoning over 13 public datasets spanning activity, instructional, and egocentric domains.\footnote{\cite{krishna2017dense,zhao2019hacs,li2024multisentence,sul2023mrhisum,tang2019coin,hendricks2017localizing,oncescu2021queryd,regneri2013grounding,zhou2018towards,sigurdsson2016hollywood,han2025shot2story,grauman2022ego4d,di2024grounded}}
Each instance is cast into a query-time format by causally truncating the segment memory at a query timestamp $t$ and attaching the current-frame window $[t{-}5\,\text{s}, t]$.
Depending on whether $t$ falls during, after, or before the annotated evidence interval, the instance is labeled as frame-answerable, memory-required, or unanswerable, so the label is governed by query timing rather than question phrasing.
This design teaches the model to determine when the current window suffices, when memory must be consulted, and when to abstain.
Generated captions serve solely as historical memory context while reference answers are grounded in human source annotations, with a 500-sample human audit confirming 94.4\% answer accuracy\extref{ (Appendix~\ref{app:strata-quality})}{ (details in the extended version)}.

\paragraph{Memory-native Tool Trajectory.}
Query-time QA teaches a model to judge context sufficiency, but not how to act when the current window falls short, namely which past segments to target, what query to formulate for \texttt{recall}, and when to inspect keyframes via \texttt{observe}. We therefore collect tool-use trajectories from a frontier-model teacher operating within our agent framework: given the current visual context, resident ToC, and memory tools, the teacher issues \texttt{recall}, optionally calls \texttt{observe}, and terminates with \texttt{finish}. Through rejection sampling, we retain only trajectories
whose final answers are judged correct by an automatic evaluator, followed
by semantic de-duplication and an LLM-judge filter, yielding 59K usable
trajectories.\extref{ These trajectories teach the model not only when to retrieve, but \emph{what} to retrieve and \emph{how} to verify.}{}

\section{Experiments}

\subsection{Setting}
\paragraph{Models and Datasets.}
In the \textit{training-free}
setting, we pair StrataMem with three closed-source
backends: GPT-4o~\cite{hurst2024gpt}, o4-mini~\cite{openai2025o3o4mini},
and GPT-5.5~\cite{openai2026gpt55}\extref{, showing that the memory
architecture serves as a general interface without model fine-tuning}{}.
In the \textit{fine-tuning} setting, we train Qwen3-VL-8B~\cite{bai2025qwen3vl}
on \textsc{StrataStream} with two-stage LoRA SFT over a frozen
vision encoder: Stage~1 uses query-time QA with causally truncated memory, and Stage~2 continues on tool-use trajectories interleaved with Stage~1 replay to restore selective retrieval without sacrificing QA accuracy. For all experiments,
streaming event segmentation uses a frozen CLIP ViT-L/14 encoder ($\tau_{\mathrm{low}}{=}0.05$, $\tau_{\mathrm{min}}{=}0.12$, $p{=}0.90$, $M{=}64$, segment bounds 3--30\,s), memory
construction uses the same VLM as the reporting backend, records are indexed with \texttt{text-embedding-3-large}, and the current
window is 5 frames at 1~FPS on OVO-Bench (3, 6, and 10 frames on StreamingBench, RTV-Bench, and LV-Bench, following their average video length). Unless otherwise specified, we report
training-free results with GPT-5.5 as the default backend.

\paragraph{Benchmarks and Baselines.}
We evaluate on four streaming and long-video benchmarks:
OVO-Bench~\cite{niu2025ovo}, RTV-Bench~\cite{xun2025rtv},
StreamingBench~\cite{lin2024streamingbench}, and
LV-Bench~\cite{wang2024lvbench}. The baseline
uniformly samples 48 frames from the full video. We report each benchmark's
official metric; evaluation protocols and training details are given in
\extref{Appendices~\ref{app:bench} and~\ref{app:strata-training}}{the extended version}.

\subsection{Main Results}

\paragraph{StrataMem strengthens streaming video understanding.} As shown in Tables~\ref{tab:ovo-main-results} and~\ref{tab:rtv-sb-results}, paired with GPT-5.5, StrataMem achieves the best non-human performance across all streaming benchmarks, reaching $70.3$ on OVO-Bench, $71.1$ on RTV-Bench, and $79.5$ on StreamingBench. The gains are concentrated in two capabilities:

\begin{itemize}
\item \emph{Real-time perception.}
On the OVO real-time tasks, StrataMem achieves $86.4$, outperforming baselines with access to up to 48 frames: a compact current-frame window provides relevant local evidence without the distracting context of dense uniform sampling.

\item \emph{Contextual understanding.}
The memory preserves historical information with explicit links to source segments for verification, which benefits questions whose evidence lies beyond the visible window. StrataMem achieves the best Backward Tracing score on OVO-Bench ($74.1$, with o4-mini) and lifts StreamingBench Anomaly and Misleading Context understanding (ACU/MCU) to $72.4/72.4$, up from $64.8/42.4$ for the GPT-5.5 base and below $52.0$ for all other baselines.
\end{itemize}

\begin{table}[t]
\centering
\small
\setlength{\tabcolsep}{0.08mm}
\begin{tabular}{
  @{}
  >{\raggedright\arraybackslash}p{1.25in}
  |
  *{3}{>{\centering\arraybackslash}p{0.286in}}
  |
  *{4}{>{\centering\arraybackslash}p{0.286in}}
  @{}
}
\toprule
\multirow{2}{*}{\textbf{Method}} &
\multicolumn{3}{c|}{\textbf{RTV-Bench}} &
\multicolumn{4}{c}{\textbf{StreamingBench}} \\
\cmidrule(lr){2-4}\cmidrule(lr){5-8}
& Acc.
& Score
& \makecell{MT\\QA}
& \makecell{RT-\\All}
& ACU
& MCU
& SQA \\
\midrule

\rowcolor{sectiongray}
\multicolumn{8}{c}{\textbf{Open-Source Video Models}}\\
Qwen2.5-VL-7B
& 40.4 & 7.1 & 37.5 & 66.0 & 33.2 & 30.1 & 34.0 \\
\hspace{0.4em}$+$ OASIS
& -- & -- & -- & 70.6 & 38.8 & 36.0 & 46.0 \\
OASIS (Qwen3-VL-8B)
& -- & -- & -- & 78.2 & 42.7 & 49.6 & 48.4 \\
Qwen2-VL-7B
& -- & -- & -- & 69.0 & 31.2 & 26.0 & 39.6 \\
VideoLLaMA3-7B
& 36.4 & 6.1 & 34.9 & -- & -- & -- & -- \\
LLaVA-OneVision-7B
& 34.5 & 4.4 & 33.6 & 71.1 & 35.6 & 36.0 & 27.3 \\
InternVL-V2-8B
& -- & -- & -- & 63.7 & 32.0 & 31.2 & 32.3 \\
IXC2.5-OL
& 47.3 & 15.4 & 38.2 & -- & -- & -- & -- \\
VideoChat-Online
& 45.8 & 12.1 & 38.2 & -- & -- & -- & -- \\
StreamChat
& -- & -- & -- & 60.1 & 28.8 & 22.4 & 32.0 \\

\midrule
\rowcolor{sectiongray}
\multicolumn{8}{c}{\textbf{Proprietary Models}}\\
GPT-4o
& 50.0 & 22.1 & 44.7 & 73.3 & 41.2 & 38.4 & 32.8 \\
Gemini 1.5 Pro
& -- & -- & -- & 75.7 & 51.4 & 40.7 & \textbf{54.8} \\
Gemini 2.0 Flash
& 42.0 & 12.0 & 38.6 & -- & -- & -- & -- \\

\midrule
\rowcolor{sectiongray}
\multicolumn{8}{c}{\textbf{StrataMem --- base vs.\ our agent}}\\
GPT-5.5 (base)
& 59.4 & 27.6 & 49.5 & 78.4 & 64.8 & 42.4 & 53.2 \\
\rowcolor{sectionblue}
$+$ StrataMem
& \textbf{71.1}\rtvgain
& \textbf{43.1}\rtvgain
& \textbf{62.2}\rtvgain
& \textbf{79.5}\rtvgain
& \textbf{72.4}\rtvgain
& \textbf{72.4}\rtvgain
& 54.4\rtvgain \\
Qwen3-VL-8B (base)
& 49.9 & 16.9 & 42.8 & 72.8 & 35.6 & 35.7 & 43.9 \\
\rowcolor{sectionblue}
$+$ StrataMem (tuned)
& 61.1\rtvgain
& 27.6\rtvgain
& 53.0\rtvgain
& 78.6\rtvgain
& 56.8\rtvgain
& 65.2\rtvgain
& \textbf{54.8}\rtvgain \\
\bottomrule
\end{tabular}
\caption{Main results on \textbf{RTV-Bench} and
\textbf{StreamingBench}. OASIS results are
from \citet{liang2026oasis}.}
\label{tab:rtv-sb-results}
\end{table}

\paragraph{\textsc{StrataStream} unlocks the framework for open models.}
Holding the StrataMem interface fixed, Qwen3-VL-8B without fine-tuning merely matches the 48-frame baseline on OVO-Bench (53.1 vs.\ 53.0) and regresses sharply on retrieval-dependent tasks (EPM $53.5\!\to\!33.3$, ASI $63.5\!\to\!41.2$), as the base model struggles to formulate effective sub-queries or localize the right evidence segment. Fine-tuning on \textsc{StrataStream} directly supervises these decisions and improves all twelve OVO subtasks over the untuned agent, raising Overall to 65.9 ($+12.9$ over the base model), surpassing all open-source baselines and closed-source 48-frame models, with the largest gains on the retrieval-bound tasks that had regressed most (EPM $+25.3$, ASI $+18.3$). The same checkpoint transfers directly to unseen benchmarks (Table~\ref{tab:rtv-sb-results}), lifting RTV-Bench accuracy by $+11.2$, reaching $56.8/65.2$ on StreamingBench ACU/MCU, and outperforming OASIS on the same Qwen3-VL-8B backbone across both benchmarks. One notable exception is REC (repetition counting), which demands high-frequency frame sampling within short intervals beyond event-level memory granularity.
\begin{figure*}[t]
\centering
\includegraphics[width=\textwidth]{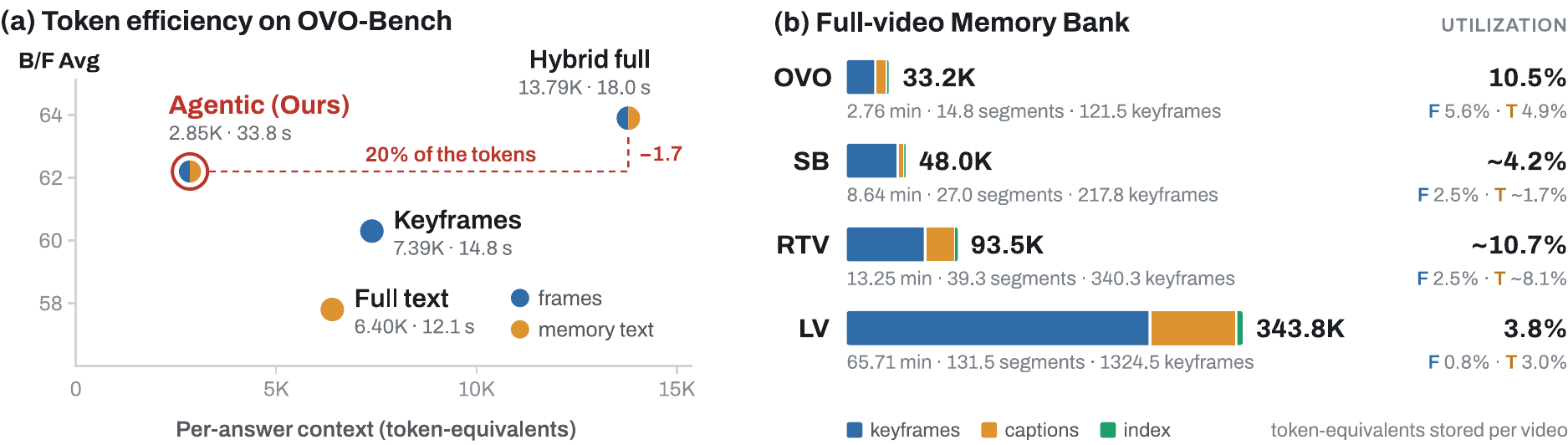}
\caption{Memory modality and token efficiency analysis.
\textbf{(a)}~Per-answer context in token-equivalents, Backward/Forward average accuracy (B/F Avg), and end-to-end latency per question on OVO-Bench under different memory access strategies.
\textbf{(b)}~Memory bank per average video on OVO-Bench, StreamingBench (SB), RTV-Bench, and LV-Bench, with per-answer utilization (current-window frames included).}
\label{fig:storage-policy}
\end{figure*}
\subsection{Ablation and Analysis}
\begin{table}[t]
\centering
\small
\setlength{\tabcolsep}{1mm}
\begin{tabular}{@{}c c | c c c c@{}}
\toprule
\makecell{\textbf{Current Window}} & \textbf{Memory} &
\textbf{RT} & \textbf{BWD} & \textbf{FWD} &
\textbf{Overall} \\
\midrule
\cmark & \xmark & 75.8 & 53.4 & 50.1 & 59.7 \\
\xmark & \cmark & 62.7 & \textbf{70.0} & 45.7 & 59.5 \\
\rowcolor{sectionblue}\cmark & \cmark &
\textbf{86.4} & 67.6 & \textbf{56.9} & \textbf{70.3} \\
\bottomrule
\end{tabular}
\caption{Temporal evidence channel ablation on OVO-Bench.}
\label{tab:abl-channels}
\end{table}
\begin{table}[t]
\centering
\small
\setlength{\tabcolsep}{1mm}
\begin{tabular*}{\columnwidth}{@{\extracolsep{\fill}}l c c c c c c@{}}
\toprule
\multirow{2}{*}{\textbf{Subset}} &
\multicolumn{3}{c}{\textbf{Direct Answer}} &
\multicolumn{3}{c}{\textbf{Memory Access}} \\
\cmidrule(lr){2-4}\cmidrule(lr){5-7}
& \textbf{Ratio (\%)} & \textbf{Acc.} &
$\boldsymbol{\Delta}_{\mathrm{base}}$ &
\textbf{Ratio (\%)} & \textbf{Acc.} &
$\boldsymbol{\Delta}_{\mathrm{base}}$ \\
\midrule
OVO-RT  & 98.8 & 86.9 & $+17.8$ & 1.2  & 40.0$^\ast$ & $-20.0$ \\
OVO-BWD & 54.7 & 69.0 & $+10.4$ & 45.3 & 64.0         & $+10.1$ \\
\midrule
LV-All  & 10.3 & 82.5 & $+10.8$ & 89.7 & 68.0         & $+25.2$ \\
\bottomrule
\end{tabular*}
\caption{Task-conditioned on-demand access on OVO-Bench and LV-Bench. Ratio denotes the percentage of questions routed to each path; $\Delta_{\mathrm{base}}$ compares against the matched raw-frame baseline. $^\ast n<20$ (OVO-RT Memory Access: 10 questions).}
\label{tab:task-on-demand}
\end{table}
\paragraph{Complementary evidence across time and modality.}
Table~\ref{tab:abl-channels} isolates temporal evidence channels: the
current window alone leads Real-Time perception (75.8 vs.\ 62.7) while
memory primarily benefits Backward tracing (70.0 vs.\ 53.4); combining
both yields the strongest overall result, though the slight Backward
drop (67.6 vs.\ 70.0) suggests current frames can distract when the
answer lies in the past. A similar complementarity holds within the
memory bank itself (Fig.~\ref{fig:storage-policy}(a)): captions lead
Backward by 12.0 points while keyframes lead Forward by 16.9, yet
neither alone matches full hybrid injection (63.9 B/F Avg).
Together, these results confirm the need for heterogeneous representations across both temporal scope and modality\extref{ (further segmentation and tool ablations in Appendices~\ref{app:seg-kf} and~\ref{app:rtv_abcd})}{}.

\paragraph{Token efficiency.}
On-demand retrieval achieves 62.2 B/F Avg with only 2.85K token-equivalents of per-answer context (20\% of the 13.79K required by full hybrid injection) while staying within 1.7 points of its accuracy (Fig.~\ref{fig:storage-policy}(a)), because the agent retrieves only the segments relevant to each question rather than injecting the entire bank. The pattern holds as videos get longer (Fig.~\ref{fig:storage-policy}(b)): the memory bank grows from 33.2K tokens on OVO (2.8\,min) to 343.8K on LV-Bench (65.7\,min), yet per-answer utilization drops from 10.5\% to 3.8\%, as longer streams accumulate proportionally more content irrelevant to any single query, widening the efficiency gain with video duration.
Meanwhile, memory construction is a one-time, query-independent cost amortized across queries, with storage growing linearly with stream length\extref{ (Appendix~\ref{app:routing})}{}.

\paragraph{On-demand retrieval reduces noise.}
Table~\ref{tab:task-on-demand} shows that the agent's escalation rate tracks evidence distance rather than video length: it answers 98.8\% of OVO Real-Time questions directly with a $+17.8$ gain over the raw-frame baseline, avoiding unnecessary retrieval that would inject irrelevant historical content, while escalating 45.3\% of OVO Backward questions ($+10.1$) and 89.7\% on LV-Bench ($+25.2$). Across the primary routed paths, both direct answering and memory access outperform the raw-frame baseline, indicating that on-demand routing improves accuracy by filtering out distracting content.

\paragraph{Tool use and training data.}
Table~\ref{tab:abl-data} shows that two-stage training is critical.
Stage~1 raises Overall from 53.1 to 64.3, primarily through
Real-Time gains, but the model learns to answer almost everything
directly (99.8\%). Adding tool trajectories
in Stage~2 recovers retrieval (43.0\% escalation) and
improves Overall to 65.9, with gains in Backward ($+1.4$) and Forward
($+3.2$), the tasks requiring historical evidence. By contrast, fine-tuning the plain 48-frame baseline without the memory interface reaches only 58.8 ($+5.8$), confirming that most of the gain comes from learning to operate memory tools. The dominant
learned pattern is \texttt{recall}$\to$\texttt{finish}, with
\texttt{recall}$\to$\texttt{observe}$\to$\texttt{finish} providing
selective visual verification.

\begin{table}[t]
\centering
\small
\setlength{\tabcolsep}{2pt}
\begin{tabular*}{\columnwidth}{@{\extracolsep{\fill}}l c c c c c@{}}
\toprule
\textbf{Training} & \textbf{Direct} & \textbf{Any tool} & \textbf{Recall} &
\textbf{Observe} & \textbf{Overall} \\
\midrule
Base     & 59.0/66.7 & 41.0/23.3 & 38.7/21.8 & 33.1/25.4 & 53.1 \\
S1: QA   & 99.8/58.0 & 0.2/--$^\dagger$ & 0.2/--$^\dagger$ & 0.0/-- & 64.3 \\
\rowcolor{sectionblue}
S2: Tool & 57.0/74.6 & 43.0/39.0 & 29.6/22.9 & 16.5/73.0 & \textbf{65.9} \\
\bottomrule
\end{tabular*}
\caption{Training data ablation and learned tool policy (Qwen3-VL-8B,
OVO-Bench). Each cell reports Ratio/Acc.: the percentage of questions routed
to that path and its conditional accuracy. S1 trains on query-time QA and S2
adds tool rollouts. Overall is the official macro average. $^\dagger$Too few questions to report accuracy.}
\label{tab:abl-data}
\end{table}

\paragraph{Sampling budget and failure modes.}
Denser sampling does not substitute for memory: raising the uniform budget of Qwen3-VL-8B from 48 to 480 frames saturates at 57.7 Overall with Backward tracing near 50 (Appendix~\ref{app:frame}), against 65.9 and 71.8 for the fine-tuned agent. The agent's remaining errors are under-sampling on counting questions and mis-localization on order-sensitive ones (Appendix~\ref{app:tool_case_study}).

\section{Conclusion}
We presented StrataMem, a memory-centric framework for streaming video understanding that organizes incoming frames into heterogeneous memory while preserving access to the original visual
evidence, and a memory-native agent that scales reasoning depth to query
difficulty with \texttt{recall} and \texttt{observe}. Experiments show that \emph{precise retrieval is more effective than exhaustive observation}: training-free, StrataMem achieves state-of-the-art results on OVO-Bench, RTV-Bench, and StreamingBench, and \textsc{StrataStream} transfers this ability to an open model. The bottleneck in streaming video understanding lies not in how many frames a model sees, but in whether it can locate the right evidence at the right time.

\paragraph{Limitations.} Event-level memory is not suited to temporally dense tasks such as repetition counting, multi-round retrieval increases per-question latency, and memory construction adds a one-time cost per stream. Our results come from single evaluation runs, so we do not report variance. Future work includes a dedicated tool for dense-sampling queries and end-to-end optimization of the retrieval policy.

\section*{Acknowledgments}
This work was done during Xin Tang's internship at Microsoft Research Asia. It is supported by the National Key R\&D Program of China under Grant Nos.~2024YFB2808800 and 2024YFB2808803.

\renewcommand{\bibfont}{\small}
\bibliography{refs}
\twocolumn[{\centering\LARGE\bfseries Appendix\par\vspace{0.3in}}]
\appendix

\begin{table*}[h]
\centering
\small
\setlength{\tabcolsep}{6pt}
\renewcommand{\arraystretch}{1.05}
\caption{\textbf{Task provenance of the Query-Time QA corpus.} Each task is
traced back to the source video collections that supply it, with the number of
QA instances contributed and the mean duration of the contributing videos. The
major contributors are listed; each task also draws a small remainder from
further sources.}
\label{tab:strata-sources}
\begin{tabular}{@{}lllrr@{}}
\toprule
\textbf{Task} & \textbf{\# Samples} & \textbf{Source dataset} & \textbf{\# Samples} & \textbf{Avg.\ dur.} \\
\midrule
\multirow{7}{*}{\shortstack[l]{Event QA\\(dense-captioning sources)}} & \multirow{7}{*}{$\sim$288k}
  & Shot2Story~\cite{han2025shot2story}        & $\sim$184k & $17$~s \\
& & ActivityNet~\cite{krishna2017dense}        & $\sim$43k  & $119$~s \\
& & Charades~\cite{sigurdsson2016hollywood}    & $\sim$19k  & $30$~s \\
& & DiDeMo~\cite{hendricks2017localizing}      & $\sim$14k  & $49$~s \\
& & HowToStep~\cite{li2024multisentence}       & $\sim$9k   & $190$~s \\
& & HACS~\cite{zhao2019hacs}                   & $\sim$9k   & $160$~s \\
& & MR-HiSum~\cite{sul2023mrhisum}             & $\sim$5k   & $197$~s \\
\midrule
\multirow{3}{*}{Temporal Grounding} & \multirow{3}{*}{$\sim$28k}
  & HACS~\cite{zhao2019hacs}                   & $\sim$17k  & $160$~s \\
& & MR-HiSum~\cite{sul2023mrhisum}             & $\sim$10k  & $197$~s \\
& & QuerYD~\cite{oncescu2021queryd}            & $\sim$0.7k & $157$~s \\
\midrule
\multirow{5}{*}{Grounded QA} & \multirow{5}{*}{$\sim$20k}
  & DiDeMo~\cite{hendricks2017localizing}      & $\sim$6k   & $50$~s \\
& & EgoTimeQA~\cite{di2024grounded}            & $\sim$4.7k & $151$~s \\
& & Shot2Story~\cite{han2025shot2story}        & $\sim$4.5k & $17$~s \\
& & ActivityNet~\cite{krishna2017dense}        & $\sim$2.8k & $120$~s \\
& & Charades~\cite{sigurdsson2016hollywood}    & $\sim$1k   & $31$~s \\
\midrule
\multirow{2}{*}{Sequential-Step Reasoning} & \multirow{2}{*}{$\sim$15k}
  & HowToStep~\cite{li2024multisentence}       & $\sim$14.6k & $191$~s \\
& & COIN~\cite{tang2019coin}                   & $\sim$0.2k  & $138$~s \\
\bottomrule
\end{tabular}
\end{table*}

\section{\datasetname{} Construction}
\label{app:strata}

\datasetname{} comprises $350{,}784$ Query-Time QA instances and $58{,}901$ tool-use trajectories, derived from an event-memory substrate of $2{,}136{,}005$ structured event records over $192{,}970$ unique public videos. This appendix documents the sources and statistics (\S\ref{app:strata-data}), the three-layer construction pipeline with the prompt used at each layer (\S\ref{app:strata-pipeline}), quality control (\S\ref{app:strata-quality}), worked examples (\S\ref{app:strata-examples}), and the training configuration
(\S\ref{app:strata-training}).

\subsection{Data Sources and Statistics}
\label{app:strata-data}

\paragraph{Video sources.}
\datasetname{} is derived from a pool of public video datasets. Table~\ref{tab:strata-sources} traces each task back to its contributing collections. 
Mean video duration consequently varies by an order of magnitude across source datasets (17\,s to 197\,s), which matters for streaming evaluation because it determines how much memory has accumulated by query time.

\paragraph{What the dataset contains.}
The \emph{Query-Time QA corpus} ($350{,}784$ rows) supervises what a streaming model should answer at a given moment, and the \emph{tool-trajectory corpus} ($58{,}901$ rows) what it should do before answering; Table~\ref{tab:strata-stats} gives their composition. The answerability label is the central supervision signal: \emph{frame answerable} means the recent frames suffice, \emph{memory required} means the evidence lies in past segments and must be retrieved, and \emph{unanswerable} means the question concerns information not yet observed or asks for a readiness judgment, so the model should withhold an answer.

\begin{algorithm}[t]
\caption{\textsc{StrataStream} Data Construction}
\label{alg:strata-construction}
\small
\begin{algorithmic}[1]
\Require Video-instruction set $\mathcal{X}=\{(V_i,Q_i,Y_i)\}_{i=1}^{N}$;
segmenter $S$; captioner $\Phi$; QA teacher $F$; agent teacher $\pi$;
memory tools $\mathcal{U}$; judge $J$
\Ensure QA set $\mathcal{D}_{\mathrm{qa}}$, trajectory set $\mathcal{D}_{\mathrm{traj}}$

\Statex \textbf{--- Layers I--II: Event Memory and Query-Time QA ---}
\State $\mathcal{D}_{\mathrm{qa}} \leftarrow [\ ]$,\; $\mathcal{P} \leftarrow [\ ]$
\For{each $(V_i, Q_i, Y_i) \in \mathcal{X}$}
  \State $\{e_{i,t}\}_{t=1}^{T_i} \leftarrow S(V_i)$
    \Comment{segment into uniform events}
  \State $m_{i,t} \leftarrow \Phi(e_{i,t})\ \forall\, t$
    \Comment{caption each event}
  \State $\mathcal{M}_i^{\leq t_q} \leftarrow
    \Call{CausalTruncate}{\{m_{i,t}\}, t_q}$
    \Comment{truncate at $t_q$}
  \State $W_i \leftarrow \Call{SampleWindow}{V_i, [t_q{-}5, t_q]}$
    \Comment{current window}
  \State $l_i \leftarrow \Call{AssignLabel}{t_q, [s, e]}$
    \Comment{answerability}
  \State $\hat{A}_i \leftarrow F(Q_i, \mathcal{M}_i^{\leq t_q}, W_i)$
  \If{$J(Q_i, Y_i, \hat{A}_i) = 1$}
    \Comment{keep judge-verified answers}
    \State Append $(Q_i, \mathcal{M}_i^{\leq t_q}, W_i, l_i, \hat{A}_i)$
      to $\mathcal{D}_{\mathrm{qa}}$
    \State Append $(V_i, Q_i, Y_i, \mathcal{M}_i)$ to $\mathcal{P}$
  \EndIf
\EndFor

\Statex
\Statex \textbf{--- Layer III: Tool Trajectories ---}
\State $\mathcal{D}_{\mathrm{traj}} \leftarrow [\ ]$
\For{each $(V_i, Q_i, Y_i, \mathcal{M}_i) \in \mathcal{P}$}
  \State $\mathrm{ToC}_i \leftarrow
    \Call{BuildTableOfContents}{\mathcal{M}_i}$
    \Comment{ToC only}
  \State $\tau_i \leftarrow \pi(Q_i, W_i, \mathrm{ToC}_i, \mathcal{U})$
    \Comment{agentic rollout}
  \State $\hat{A}_i \leftarrow \Call{FinalAnswer}{\tau_i}$
  \If{$J(Q_i, Y_i, \hat{A}_i) = 1$ \textbf{and}
      $\Call{LastAction}{\tau_i} = \texttt{finish}$}
    \State Append $\tau_i$ to $\mathcal{D}_{\mathrm{traj}}$
  \EndIf
\EndFor
\State $\mathcal{D}_{\mathrm{traj}} \leftarrow
  \Call{Deduplicate}{\mathcal{D}_{\mathrm{traj}}}$
\State \Return $\mathcal{D}_{\mathrm{qa}},\; \mathcal{D}_{\mathrm{traj}}$
\end{algorithmic}
\end{algorithm}

\subsection{Construction Pipeline}
\label{app:strata-pipeline}

Construction proceeds in three layers: event-level captioning converts raw
video into a temporally indexed text memory, query-time QA turns that memory
into causally truncated question--answer instances, and trajectory distillation
records how a memory-native teacher retrieves evidence
(Algorithm~\ref{alg:strata-construction}). Each layer's prompt is
given in Tables~\ref{tab:strata-caption-prompt}--\ref{tab:strata-tool-prompt}.

\subsubsection{Layer I: Event Memory Substrate}
\label{app:strata-caption}

Each video is divided into uniform segments of approximately 5\,s (capped at 40
segments per video) for captioning throughput, with frames sampled at 1\,FPS up
to 10 frames per segment. A strong VLM (GPT-5.1 for 36K source videos,
GPT-5.4-mini for the remaining 160K; 195,802 source entries covering 192,970
unique videos) generates a structured JSON record per segment
(Table~\ref{tab:strata-caption-prompt}), containing a one-sentence
table-of-contents entry, detail sentences, and an event list with actor,
predicate, object, and status fields. Captioning is stateless across segments:
no previous caption or activity phase is passed between calls. The released
memory retains the table-of-contents line, detail sentences, and serialized
event list per segment, together with its $[start, end]$ interval. Of
2,136,005 segments, 218 (0.01\%) failed after retries; 195,712 source entries
are fully captioned.

\subsubsection{Layer II: Query-Time QA}
\label{app:strata-qa}

For each source annotation, we generate a single question shared across all
query times (Table~\ref{tab:strata-question-examples}). The prompt forbids timing-revealing wording such as future markers (\emph{next}, \emph{later}) or recency markers (\emph{just now}); a programmatic check strips residual markers
and rejects surviving candidates with up to four regeneration attempts. Two
branches bypass generation: caption-derived memory questions draw from six fixed
surface forms (Table~\ref{tab:strata-question-examples}c),
and readiness rows wrap a memory question as a Yes/No sufficiency judgment. A
GPT-5.4-mini teacher then answers each instance under the prompt of
Table~\ref{tab:strata-qa-prompt} with tools disabled; 25\% of retained rows are
additionally converted to four-option multiple choice.

\paragraph{Temporal placement and answerability.}
Each instance is anchored at a query time $t$: caption history is truncated at
$t$ and a recent window $[t{-}5\text{s},\,t]$ is attached at 1\,FPS (up to 5
frames), reproducing what a streaming model would hold at that moment. The same
question is placed at three different moments relative to the source event
$[s, e]$: asking at $s{+}(e{-}s)/2$ yields \emph{frame-answerable} (evidence on
screen), at $e{+}\delta$ yields \emph{memory-required} (evidence has passed),
and at $s{-}\delta$ yields \emph{unanswerable} (evidence not yet observed),
where $\delta{=}2$\,s. The answerability class is thus determined entirely by
when the question is asked, not how it is phrased.

\begin{table}[t]
\centering
\small
\setlength{\tabcolsep}{4pt}
\caption{\textbf{Generated questions.} (a) One generated question reused at two
ask times on the same video, which is what makes the answerability contrast
controlled for wording. (b) Generated questions across task types. (c) The
caption-memory partition instead draws from six fixed surface forms.}
\label{tab:strata-question-examples}
\begin{tabularx}{\columnwidth}{@{}lX@{}}
\toprule
\multicolumn{2}{@{}l}{\textit{(a) One question, two ask times}} \\
\midrule
Question & \emph{What is happening in the match during this scene?} \\
$t=70.1$~s & \textbf{unanswerable} --- ``The available context does not contain
enough information to answer this question.'' \\
$t=90.5$~s & \textbf{frame answerable} --- ``Water polo players are jostling for
position around the goal, with a player controlling the ball.'' \\
\midrule
\multicolumn{2}{@{}l}{\textit{(b) Generated questions by task}} \\
\midrule
Event QA           & \emph{What is the woman doing with her shoes?} \\
Grounded QA        & \emph{What is the man doing with his muffler?} \\
Temporal grounding & \emph{What is happening in the video during the main event?} \\
Sequential step    & \emph{What action is shown with the unsalted butter in the skillet pan?} \\
\midrule
\multicolumn{2}{@{}l}{\textit{(c) Caption-memory fixed forms}} \\
\midrule
recall action  & \emph{What was happening earlier before the current moment?} \\
event summary  & \emph{Can you briefly summarize the earlier activity?} \\
object recall  & \emph{Which object or item was central to the earlier activity before now?} \\
spatial recall & \emph{What was the setting of the earlier activity before now?} \\
counting       & \emph{What repeated or ongoing action had happened earlier before now?} \\
temporal order & \emph{What happened after the earlier moment when \code{<prev>}?} \\
\bottomrule
\end{tabularx}
\end{table}

\subsubsection{Layer III: Tool Trajectories}
\label{app:strata-traj}

The same QA instances are re-presented to the teacher within our memory-native
agent framework. Instead of full segment memory, the teacher receives only a
table of contents (one line per segment) and must invoke tools to obtain further
evidence. Three tools are exposed (Table~\ref{tab:strata-tool-prompt}):
\texttt{recall}, \texttt{observe}, and \texttt{finish}, with a
maximum of five tool rounds. After the filters of \S\ref{app:strata-quality}
and semantic de-duplication, 58,901 trajectories remain. The dominant patterns
are \texttt{recall}$\to$\texttt{finish} (39,508), direct \texttt{finish}
(13,918), and \texttt{recall}$\to$\texttt{observe}$\to$\texttt{finish}
(3,819): one retrieval usually suffices, and visual verification is invoked
selectively.

\subsection{Quality Control}
\label{app:strata-quality}

\paragraph{Instance-level filtering.}
Both data partitions pass through multi-stage quality gates. Query-Time QA
candidates are first screened by a tautology and degeneracy filter, then by an
answer-correctness judge (Table~\ref{tab:strata-judge-prompt}) that compares the
teacher's answer against the source annotation, and finally by a language filter
that removes non-English outputs. Tool trajectories pass a structural gate
requiring explicit \texttt{finish} termination and answerability-consistent tool
use (e.g., memory-required trajectories must call \texttt{recall}); rows with
deterministic answers (multiple-choice letters, Yes/No readiness) are accepted
by rule, while free-text answers are verified by an LLM semantic judge.

\paragraph{Deduplication and contamination audit.}
Exact deduplication via SHA-256 over the canonically serialized input--target
payload removes duplicate rows arising from repeated source annotations. To
prevent benchmark contamination, we audit overlap against OVO-Bench, RTV-Bench,
StreamingBench, and LV-Bench through identifier matching, exact question--answer
matching, and content-level perceptual hashing; the full exclusion manifest is
released alongside the data.

\paragraph{Human audit.}
We manually audited 500 stratified samples. For answers, 472 (94.4\%) are fully
correct, 20 partly correct, and 8 unclear. Answerability labels agree with the
annotators on 380 of 450 applicable samples (84.4\%).
Evidence timestamps match fully in 85\%, partly in 12\%, and not in 3\% of
cases.

\subsection{Data Examples}
\label{app:strata-examples}
Table~\ref{tab:strata-examples-full} shows one released instance of each data
type verbatim (system prompts and long captions elided): a segment caption
record, one QA row per answerability class, and a trajectory with the dominant
\texttt{recall}$\rightarrow$\texttt{finish} shape.

\subsection{Training Details}
\label{app:strata-training}

\paragraph{Two-stage curriculum.}
We apply supervised fine-tuning with LoRA adapters over a frozen vision encoder
in two stages. Stage~1 trains on 128K Query-Time QA rows balanced by
answerability, with a 2K validation split; the checkpoint at step 1,000
(selected by held-out loss) initializes Stage~2. Stage~2 trains on 99,902 rows:
57,902 tool trajectories plus a 42K replay sample re-drawn from the Stage~1
pool and rewritten as single-turn \texttt{finish} calls. The replay ensures
the model sees the same question both with full memory (answer directly) and
with only the table of contents (retrieve first), which is what supervises
the sufficiency judgment. Loss is applied to assistant turns only.

\paragraph{Configuration.}
Both stages update the same LoRA adapter (rank 64, $\alpha{=}128$, dropout 0.05)
applied to all attention and MLP projections, yielding 174.6M trainable
parameters with the vision tower frozen. Stage~1 trains for 2 epochs at a
learning rate of $1{\times}10^{-4}$ with max sequence length 4,096; Stage~2
initializes from the Stage~1 checkpoint, halves the learning rate to
$5{\times}10^{-5}$, and extends the sequence length to 8,192 to accommodate
multi-turn tool trajectories. Both stages use a cosine schedule, bf16 precision,
an effective batch size of 128, and DeepSpeed ZeRO-2 sharding. Training ran on
8$\times$A100-40GB for 33 hours total (264 A100-hours).

\begin{table}[h]
\centering
\small
\setlength{\tabcolsep}{4pt}
\caption{\textbf{Composition of the two released corpora.} Answerability and
task are two groupings of the same rows; each block sums to $100\%$. A
deterministic $25\%$ of each answerability class is converted to four-option
multiple choice ($83{,}874$ MCQ vs.\ $266{,}910$ free-text rows); the
$14{,}999$ Yes/No readiness rows are never converted.}
\label{tab:strata-stats}

\begin{tabularx}{\columnwidth}{@{}lXrrr@{}}
\toprule
Corpus & Partition & Rows & \% & MCQ \\
\midrule
\multirow{8}{*}{\parbox{1.8cm}{Query-time QA\\($350{,}784$)}}
 & frame answerable   & 203{,}958 & 58.1\% & 25.0\% \\
 & memory required    & 118{,}615 & 33.8\% & 24.9\% \\
 & unanswerable       &  28{,}211 &  8.0\% & 12.0\% \\
\cmidrule(l){2-5}
 & event QA           & 287{,}761 & 82.0\% & -- \\
 & temporal grounding &  28{,}241 &  8.1\% & -- \\
 & grounded QA        &  19{,}911 &  5.7\% & -- \\
 & sequential step    &  14{,}871 &  4.2\% & -- \\
\midrule
\multirow{8}{*}{\parbox{1.8cm}{Tool trajectories\\($58{,}901$)}}
 & memory required    &  43{,}923 & 74.6\% & -- \\
 & frame answerable   &  11{,}704 & 19.9\% & -- \\
 & unanswerable       &   3{,}274 &  5.6\% & -- \\
\cmidrule(l){2-5}
 & event QA           &  52{,}938 & 89.9\% & -- \\
 & temporal grounding &   3{,}115 &  5.3\% & -- \\
 & grounded QA        &   2{,}296 &  3.9\% & -- \\
 & sequential step    &     552 &  0.9\% & -- \\
\bottomrule
\end{tabularx}
\end{table}

\begin{table}[t]
\caption{Answer-correctness judge prompt, abridged verbatim. It
validates the teacher's answer against the source annotation; it does not
assign answerability.}
\label{tab:strata-judge-prompt}
\begin{tcolorbox}[
  width=\columnwidth,
  colback=white,
  colframe=black,
  boxrule=0.4pt,
  arc=0pt,
  left=4pt,
  right=4pt,
  top=4pt,
  bottom=4pt,
  before skip=6pt,
  after skip=4pt
]
\small
\promptrole{Answer-correctness judge} \\[0.3em]
You are a LENIENT video-QA judge. Decide whether the CANDIDATE answer
semantically covers the core events of the REFERENCE (gold) answer. \\[0.3em]
Judging rules --- follow strictly: \\
1. DO NOT require the candidate to match the reference word-for-word or in
length. The candidate is often longer and adds visual details (colors, named
entities, scene attributes, on-screen text) that come from real video frames;
these are NOT errors. \\
2. CORE EVENT COVERAGE: split the reference into N core events (each
\emph{``From $t_1$ to $t_2$, \ldots''} line counts as one). Award score=1 when
the candidate covers at least $\lceil N/2\rceil$ of those core events (semantic
match is enough --- wording can differ). \\
3. TIMESTAMP TOLERANCE: candidate timestamps within $\pm5$~s of the reference
are aligned. The candidate may also split a single reference event into 2-3
finer sub-events; that is fine. \\
4. EXTRA DETAILS DO NOT HURT: new details that do not contradict the reference
are allowed. \\
5. Score=0 only if the candidate's main events are unrelated, contradict a core
reference event, cover fewer than $N/2$ core events, or have completely
scrambled temporal ordering. \\[0.3em]
Respond ONLY with a strict JSON object:
\code{\{"score": 0 or 1, "reason": "<=80 chars"\}}
\end{tcolorbox}
\end{table}

\begingroup
\setcounter{dbltopnumber}{6}
\setcounter{totalnumber}{6}
\renewcommand{\dblfloatpagefraction}{0.70}
\setlength{\dblfloatsep}{8pt plus 2pt minus 2pt}
\begin{table*}[p]
\centering
\small
\setlength{\tabcolsep}{4pt}
\caption{One example of each data type, verbatim from the release.
\texttt{[\ldots]} marks elision.}
\label{tab:strata-examples-full}
\begin{tabularx}{\textwidth}{@{}lX@{}}
\toprule
\multicolumn{2}{@{}l}{\textit{(a) Event-level caption record}} \\
\midrule
\texttt{segment\_timestamps[0]} & \texttt{[0.0, 4.0]} \\
\texttt{context\_segments[0]} & A motocross rider speeds across a dirt track
through a grassy hillside. The first two frames show a dirt clearing beside a
grassy, shrub-covered slope. In the final frame, a rider on a small dirt bike
enters and moves quickly across the open ground, with the bike slightly
airborne over uneven terrain. \texttt{Events:} motorbike rider rides across
dirt clearing [ongoing]; motorbike rider travels over uneven ground [ongoing] \\
\midrule
\multicolumn{2}{@{}l}{\textit{(b) QA --- frame answerable} ($t=8.3$\,s)} \\
\midrule
Memory & \texttt{active\_segment=seg2 | 4.2--8.3s} \quad (summary withheld) \\
Question & Multiple choice, four options \\
Answer & \texttt{C} --- ``A dog drinking from a bowl'' \\
\midrule
\multicolumn{2}{@{}l}{\textit{(c) QA --- memory required} ($t=9.7$\,s)} \\
\midrule
Memory & \texttt{[seg1 | 0.0--4.8s]} A man walks into a small kitchen and
stops near the cooking area. \texttt{[\ldots]} \\
Question & What happened after the earlier moment when \texttt{[\ldots]}? \\
Answer & He walked into the kitchen, approached the stove area, and stopped
facing the cooking space. \\
\midrule
\multicolumn{2}{@{}l}{\textit{(d) QA --- unanswerable} ($t=8.0$\,s; anchor
event starts at $10.0$\,s)} \\
\midrule
Memory & \texttt{[seg1 | 0.0--5.0s]} Title card appears for World Tai Chi \&
Qi Gong Day. \texttt{[\ldots]} \\
Answer & The available context does not contain enough information to answer
this question. \\
\midrule
\multicolumn{2}{@{}l}{\textit{(e) Trajectory ---}
\texttt{recall}$\rightarrow$\texttt{finish} ($t=7.9$\,s)} \\
\midrule
ToC & \texttt{seg0: 0--4s | A shaggy dog rests quietly on a couch in dim
light. [\ldots]} \\
Question & What was happening earlier before the current moment? \\
Turn 1 & \texttt{<tool\_call>\{"name": "recall", "arguments":
\{"query": "earlier before current moment", "top\_k": 5\}\}</tool\_call>} \\
Turn 2 & \texttt{<tool\_call>\{"name": "finish", "arguments":
\{"answer": "[\ldots]", "scope": "history",
"sufficient": true\}\}</tool\_call>} \\
\bottomrule
\end{tabularx}
\end{table*}
\begin{table*}[p]
\centering
\small
\fbox{
\begin{minipage}{0.94\linewidth}
\promptrole{User} (sent with the segment's $1$--$10$ frames) \\[0.3em]
You are analyzing \code{\{n\}} keyframes from a single video segment, shown in
temporal order. Provide structured memory for a future online video agent. \\[0.4em]
Output in this EXACT JSON format: \\
\code{\{"toc": "<ONE sentence: what is happening in this segment --- max 20 words>",} \\
\code{ "detail": "<2-3 sentences: detailed actions across frames, object interactions, spatial relationships, temporal order>",} \\
\code{ "events": [\{"predicate": "<verb phrase>", "actor": "<who>", "object": "<what>", "status": "setup|ongoing|completed|instant|repeated", "count\_delta": 0, "evidence": "<short visual evidence>"\}],} \\
\code{ "entities": \{"entity\_name": \{"identity": "...", "appearance": "...", "notable\_state": "..."\}\},} \\
\code{ "phase": \{"name": "<3-5 word description of the current activity phase, or empty string if unchanged>", "transition": "<brief description of what caused the phase change, or empty string if unchanged>"\}\}} \\[0.4em]
Event rules: \\
- Extract 1-12 observable event atoms in chronological order across the frames. \\
- Split repeated micro-actions into separate event atoms when visible; if the
same completed action repeats multiple times, use status "repeated" and
count\_delta equal to the visible repetitions. \\
- Use count\_delta $>$ 0 only for completed/instant/repeated actions. Use 0 for
setup, approach, intention, or ongoing actions whose outcome is not yet visible. \\
- For current-information sufficiency, distinguish setup/approach from completed
outcome. Do not mark an outcome completed unless it is visually explicit. \\
- Keep predicate as a compact verb phrase such as "opens lid", "shows item to
camera", "lifts object and places it down". \\[0.4em]
Entity selection rules: \\
- Include ONLY people/agents, tools being used, objects being interacted with,
and goal-state objects. \\
- Aim for 5-15 entities per segment.
\end{minipage}}
\caption{Event-level captioning prompt, verbatim. \code{\{n\}} is the segment's
frame count ($1$--$10$). }
\label{tab:strata-caption-prompt}
\end{table*}
\begin{table*}[p]
\centering
\small
\fbox{
\begin{minipage}{0.94\linewidth}
\promptrole{System} \\[0.3em]
You are a streaming video memory agent. You observe a video stream in real-time
and can answer questions about what has happened. \\[0.4em]
\textbf{\#\# Visual Context} \\
The image frames attached to the first message are the CURRENT frames at the
question timestamp --- not arbitrary snapshots and not historical retrieval
results. Use them directly for any question about the present moment. \\[0.3em]
You have been provided with a memory summary of the video stream so far. Use
this context along with any attached frames to answer the question directly. If
the context contains \code{=== Current Workspace ===}, read it and the attached
frames for current questions. Use \code{=== History Memory ===} for prior
events, counts, and sequences. \\[0.3em]
Important: \\
- Look at any attached frames and the memory context to answer directly. \\
- For multiple-choice questions, answer with ONLY the option letter (e.g., "A"). \\
- Keep answers concise and factual. \\
- If the question asks you to respond with a letter (A, B, C, D, E), your final
answer must be exactly one letter. \\
- If neither the current frames nor the memory context contain enough
information to answer the question, say so explicitly rather than guessing. \\[0.5em]
\promptrole{User} \\
\code{<video>} \\
\code{=== Current Workspace ===} \\
\code{- scope=...} \quad \code{- query\_time=<t>s} \\
\code{- attached\_current\_frames=already provided as round-0 images [t-5s, t]} \\
\code{- active\_segment=seg<k> | <a>-<b>s | <summary>} \\
\code{=== History Memory ===} \\
\code{=== Full Segment Memory (N segments) ===} \\
\code{\quad [seg<k> | <a>-<b>s] <caption>} \\
\code{=== Question ===} \code{<question>}
\end{minipage}}
\caption{Query-Time QA prompt, verbatim (system) and schematic (user). Tools are
disabled for this layer.}
\label{tab:strata-qa-prompt}
\end{table*}
\begin{table*}[p]
\centering
\small
\fbox{
\begin{minipage}{0.94\linewidth}
\promptrole{Tool surface} (four tools exposed) \\[0.3em]
\code{recall(query: str, top\_k: int = 5)} \\
Search the event memory written before the query time; returns ranked segment
summaries. \\[0.3em]
\code{observe(target: str | null, timestamp: float | null, question: str | null,} \\
\code{\quad frame\_idx: int | null, window\_sec: float | null,} \\
\code{\quad max\_frames: int = 8, frame\_source: "auto"|"sampled"|"keyframes" = "auto")} \\
Inspect keyframes from a stored segment. Exactly one of \code{target} (a segment
id) or \code{timestamp} (seconds) must be given. \\[0.3em]
\code{finish(answer: str, scope: "current"|"history"|"mixed"|"no\_frame",} \\
\code{\quad sufficient: bool, confidence: "low"|"medium"|"high",} \\
\code{\quad evidence\_refs: list[str], missing\_evidence: str | null)} \\
Submit the final answer with an explicit sufficiency judgment and terminate.
Only \code{answer} is required. \\[0.5em]
\promptrole{Assistant turn format} \\
\code{<tool\_call>\{"name": "<tool>", "arguments": \{...\}\}</tool\_call>} \\[0.5em]
\promptrole{User} (round 0) \\
\code{<video>} \\
\code{=== Current Workspace ===} \\
\code{- scope=...} \quad \code{- query\_time=<t>s} \\
\code{- attached\_current\_frames=already provided as round-0 images [t-5s, t];} \\
\code{\quad do not use the observe tool to inspect them} \\
\code{=== History Memory ===} \\
\code{=== Video Table of Contents (N segments) ===} \\
\code{\quad seg<k>: <a>-<b>s | <one-line summary>} \\
\code{=== Question ===} \code{<question>}
\end{minipage}}
\caption{Tool surface and wire format used to collect the trajectories.
Assistant turns are a single \code{<tool\_call>} block with no surrounding text.
The full system prompt ($6{,}389$ characters, identical for every released row)
is released alongside the data.}
\label{tab:strata-tool-prompt}
\end{table*}

\clearpage
\endgroup

\clearpage
\twocolumn[{%
\centering
\includegraphics[width=\textwidth]{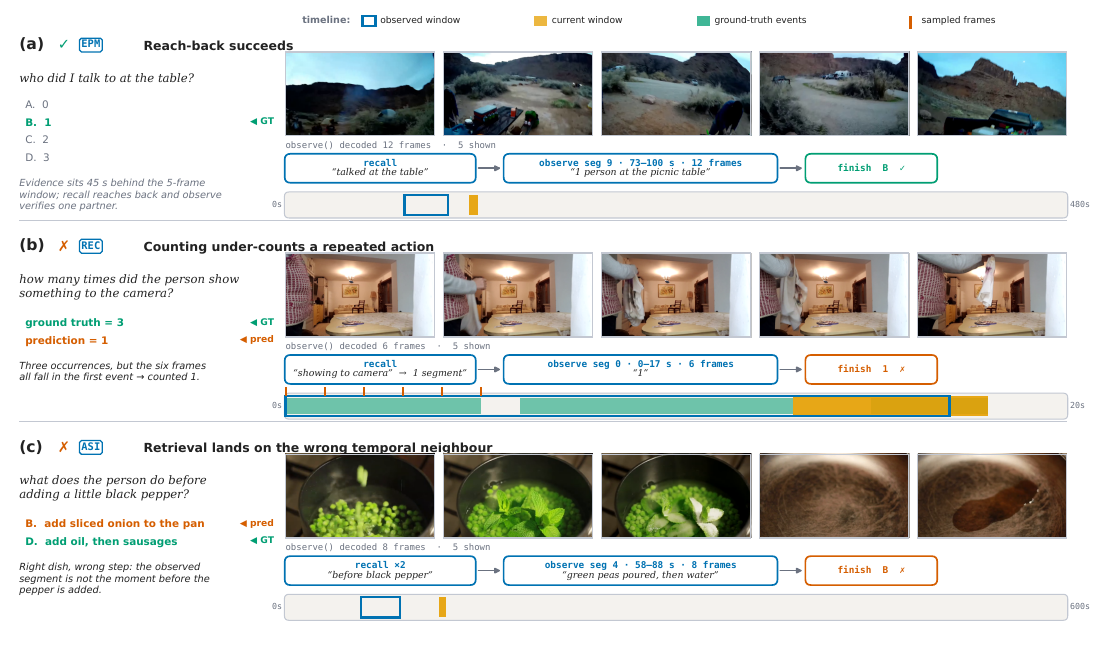}
\captionof{figure}{Qualitative agent trajectories on OVO-Bench.
Each row shows one \texttt{recall}$\to$\texttt{observe}$\to$\texttt{finish}
loop with decoded frames and a timeline.
\textbf{(a)}~Success: evidence lies 45\,s behind the window; the agent recalls
and visually confirms the answer.
\textbf{(b)}~Counting failure: a repeated action occurs three times across the
stream, but sparse within-segment sampling captures only the first occurrence.
\textbf{(c)}~Order-sensitive failure: the agent retrieves a semantically matched
segment that is not the temporally adjacent one, producing a confident but
mis-localized answer.}
\label{fig:trajectory-cases}
\vspace{1.2em}
}]

\section{Qualitative Tool-Use Case Study}
\label{app:tool_case_study}

We trace three realized agent loops from the default run
(Figure~\ref{fig:trajectory-cases}). In (a), the evidence lies 45\,s behind the
window; the agent recalls the matching segment and confirms it visually, while
easier questions pass the sufficiency gate without retrieval. The two failures
are complementary. In (b), retrieval finds the right segment, but the observed
frames cover only the first of three repetitions, so the agent answers ``1'';
this calls for a denser \texttt{observe} budget on counting queries rather than
wider retrieval, and is why REC is excluded from the backward/forward averages.
In (c), asked what happens \emph{before} adding pepper, the agent retrieves a
semantically matched but temporally non-adjacent segment; this calls for
temporal-order constraints in the index rather than denser sampling.

\section{Additional Experiment}
\label{app:bench}
\label{ref:exp}

\subsection{Segmentation and Keyframe Selection}
\label{app:seg-kf}

\paragraph{Segmentation strategy.}
Table~\ref{tab:abl-seg} compares segmentation strategies under full memory
injection (C-mode) on the OVO 20\% subset. Our adaptive CLIP-$\Delta$ with
per-video $P_{90}$ threshold achieves the best Overall (70.0) with only 14.8
segments per video, while the strongest fixed window (5\,s) requires 58.8
segments to reach a comparable 69.5. The gain concentrates in Backward Tracing
(77.1 vs.\ 64.6), confirming that content-aware boundary placement recovers
event structure more efficiently than dense uniform segmentation.
Shot-boundary detection with TransNetV2~\cite{soucek2020transnetv2} yields
28.9 segments per video but only 64.0 Overall.

\paragraph{Keyframe selection.}
Table~\ref{tab:abl-kf} compares within-segment keyframe selection under full
keyframe injection (B-mode) on the full OVO benchmark. Uniform temporal spacing
and CLIP-$\Delta$ Max achieve comparable overall results (58.3 vs.\ 58.8), with
uniform stronger on Real-Time (66.5 vs.\ 62.9) and CLIP-$\Delta$ Max stronger
on Backward (65.7 vs.\ 61.6).

\paragraph{Retrieval strategy comparison.}
Table~\ref{tab:abl-memory-retrieve} compares four strategies. Since LV-Bench
provides ground-truth evidence segments, we additionally report retrieval
quality (Hit, IoU, Precision). Full injection is strongest on
short-video OVO (46.0) but collapses on LV-Bench (47.4), where the full
history exceeds the context window and is truncated, discarding early content
that may contain the answer. Agentic RAG avoids this by retrieving selectively,
achieving 69.0 on LV-Bench with better retrieval quality (Hit 64.1, IoU .174)
than vanilla RAG (58.6, .150). LLM selector yields the highest precision
(.320) and accuracy (71.2) but introduces an extra LLM call per question.

\begin{table}[h]
\centering
\caption{Segmentation strategy ablation (OVO 20\% subset, o4-mini).}
\label{tab:abl-seg}
\scriptsize
\setlength{\tabcolsep}{3pt}
\renewcommand{\arraystretch}{1.05}
\begin{tabular}{@{}l r c c c c@{}}
\toprule
\textbf{Strategy} & \textbf{\#Seg} &
\textbf{RT} & \textbf{BWD} & \textbf{FWD} & \textbf{Overall} \\
\midrule
\multicolumn{6}{@{}l}{\textit{Adaptive segmentation}} \\
\quad CLIP-$\Delta$ dual threshold & 15.0 & 82.5 & 68.1 & 54.7 & 68.4 \\
\rowcolor{sectionblue}
\quad CLIP-$\Delta$ + $P_{90}$ (ours) & 14.8 & 81.8 & \textbf{77.1} & 51.0 &
\textbf{70.0} \\
\quad Peak trigger & 22.5 & 83.5 & 60.8 & 47.6 & 64.0 \\
\midrule
\multicolumn{6}{@{}l}{\textit{Fixed-window segmentation}} \\
\quad 5\,s & 58.8 & \textbf{84.2} & 64.6 & \textbf{59.6} & 69.5 \\
\quad 10\,s & 29.6 & 82.2 & 65.9 & 56.9 & 68.3 \\
\quad 30\,s & 10.2 & 83.2 & 60.8 & 55.1 & 66.4 \\
\midrule
\multicolumn{6}{@{}l}{\textit{Shot-boundary detection}} \\
\quad TransNetV2 & 28.9 & 75.2 & 68.1 & 48.8 & 64.0 \\
\bottomrule
\end{tabular}
\end{table}

\begin{table}[h]
\centering
\caption{Keyframe selection ablation (OVO full benchmark, B-mode, o4-mini).}
\label{tab:abl-kf}
\scriptsize
\setlength{\tabcolsep}{3pt}
\renewcommand{\arraystretch}{1.05}
\begin{tabular}{@{}l r c c c c@{}}
\toprule
\textbf{Selector} & $n$ &
\textbf{RT} & \textbf{BWD} & \textbf{FWD} & \textbf{Overall} \\
\midrule
Uniform & 3035 & \textbf{66.5} & 61.6 & 46.7 & 58.3 \\
CLIP-$\Delta$ Max & 3035 & 62.9 & \textbf{65.7} & \textbf{47.3} & \textbf{58.8} \\
\bottomrule
\end{tabular}
\end{table}

\begin{table}[h]
\centering
\small
\setlength{\tabcolsep}{1mm}
\begin{tabular*}{0.92\columnwidth}{@{\extracolsep{\fill}}l c c c c c@{}}
\toprule
\multirow{2}{*}{\textbf{Strategy}} &
\multirow{2}{*}{\makecell{\textbf{OVO}\\\textbf{Recall Acc.}}} &
\multicolumn{4}{c}{\textbf{LV-Bench}} \\
\cmidrule(lr){3-6}
& & \textbf{Acc.} & \textbf{Hit} & \textbf{IoU} & \textbf{Prec.} \\
\midrule
Full injection & \textbf{46.0} & 47.4 & -- & -- & -- \\
Vanilla RAG & 35.9 & 69.1 & 58.6 & .150 & .218 \\
\rowcolor{sectionblue}Agentic RAG & 38.8 & 69.0 & 64.1 & .174 & .235 \\
LLM selector & 38.4 & \textbf{71.2} & \textbf{65.3} &
\textbf{.184} & \textbf{.320} \\
\bottomrule
\end{tabular*}
\parbox{\columnwidth}{\small
We use the LV-Bench-provided \texttt{clue\_start}/\texttt{clue\_end}
annotations as the gold interval $G=[t_s,t_e]$. For returned segments $R_i$,
Hit is the percentage of questions with any $|R_i\cap G|>0$; IoU is the
mean per-question $\max_i |R_i\cap G|/|R_i\cup G|$; and Prec.\ is the mean
fraction of returned segments overlapping $G$.}
\caption{Retrieval strategy comparison on OVO-Bench and LV-Bench.}

\label{tab:abl-memory-retrieve}
\end{table}

\subsection{Frame Sampling Ablation}
\label{app:frame}

\paragraph{Uniform frame budget.}
Table~\ref{tab:qwen3vl8b-ablation} shows that increasing the uniform
frame-sampling budget from 48 to 240 substantially improves Qwen3-VL-8B,
with Overall rising from 53.0 to 57.7, mainly driven by Real-Time gains
(62.5 to 70.8). However, doubling the budget further to 480 frames yields no
additional overall improvement (57.7), with only marginal perception gains
(71.7) and a slight Backward drop (50.4 to 49.3). The 480-frame online variant
achieves 56.6, slightly below its offline counterpart. These results confirm
that performance benefits from additional frames up to a moderate budget, but
beyond that point simply increasing visual coverage yields diminishing returns.

\paragraph{Question-point injection.}
Table~\ref{tab:gpt55-no-prime-sweep} isolates the frame effect by injecting $N$
frames at the question point without any memory context. A single frame is
clearly insufficient (43.6 Overall), while 5 frames achieves the best result
(63.4). Increasing to 7 frames does not improve further (61.8), confirming that
a small number of well-placed frames is more effective than denser sampling.

\begin{table}[h]
\centering
\captionsetup{font=footnotesize}
\caption{Qwen3-VL-8B under uniform frame-sampling budgets on OVO-Bench.}
\label{tab:qwen3vl8b-ablation}
\scriptsize
\setlength{\tabcolsep}{4pt}
\renewcommand{\arraystretch}{1.05}
\begin{tabular}{@{}l c c c c@{}}
\toprule
\textbf{Frames} & \textbf{RT} & \textbf{BWD} & \textbf{FWD} & \textbf{Overall} \\
\midrule
48 & 62.5 & 48.9 & 47.5 & 53.0 \\
240 & 70.8 & 50.4 & 51.9 & \textbf{57.7} \\
480 & \textbf{71.7} & 49.3 & \textbf{52.2} & \textbf{57.7} \\
480 (online) & 68.8 & \textbf{54.6} & 46.3 & 56.6 \\
\bottomrule
\end{tabular}
\end{table}

\begin{table}[h]
\centering
\captionsetup{font=footnotesize}
\caption{GPT-5.5 question-point frame injection on OVO-Bench (no memory context).}
\label{tab:gpt55-no-prime-sweep}
\scriptsize
\setlength{\tabcolsep}{4pt}
\renewcommand{\arraystretch}{1.05}
\begin{tabular}{@{}l c c c c@{}}
\toprule
\textbf{Frames} & \textbf{RT} & \textbf{BWD} & \textbf{FWD} & \textbf{Overall} \\
\midrule
1 & 49.6 & 47.1 & 33.9 & 43.6 \\
3 & 76.1 & 53.4 & 50.1 & 59.8 \\
5 & \textbf{83.6} & \textbf{57.2} & 49.5 & \textbf{63.4} \\
7 & 76.9 & 56.6 & \textbf{51.8} & 61.8 \\
\bottomrule
\end{tabular}
\end{table}
\subsection{Memory Access Ablation}
\label{app:rtv_abcd}

Table~\ref{tab:rtv-abcd-detail} reports the full sub-dimension breakdown of the memory modality ablation on RTV-Bench and OVO-Bench. The category-level scores (Perception,
Understanding, Reasoning) are micro-averages of their respective sub-dimensions. Table~\ref{tab:ovo-detail} reports the full 15-subtask breakdown on OVO-Bench across all evaluated backends.

\begin{table*}[h]
\centering
\caption{RTV-Bench modality ablation and fine-tuning results with sub-dimension
breakdown. Perception = TP/VP/SP, Understanding = IA/PU/GU, Reasoning = SR/FP
(micro within each category).}
\label{tab:rtv-abcd-detail}
\scriptsize
\setlength{\tabcolsep}{2.1pt}
\renewcommand{\arraystretch}{1.04}
\resizebox{\textwidth}{!}{%
\begin{tabular}{@{}l c | c c | c c c c | c c c c | c c c | c c c@{}}
\toprule
\multirow{2}{*}{\textbf{Method}} &
\multirow{2}{*}{\textbf{Frames}} &
\multicolumn{2}{c|}{\textbf{Overall}} &
\multicolumn{4}{c|}{\textbf{Perception}} &
\multicolumn{4}{c|}{\textbf{Understanding}} &
\multicolumn{3}{c|}{\textbf{Reasoning}} &
\multicolumn{3}{c}{\textbf{Question Type}} \\
\cmidrule(lr){3-4}\cmidrule(lr){5-8}\cmidrule(lr){9-12}\cmidrule(lr){13-15}\cmidrule(lr){16-18}
& & Acc. & Score
& TP & VP & SP & \textit{Avg.}
& IA & PU & GU & \textit{Avg.}
& SR & FP & \textit{Avg.}
& FQA & MTQA & Aux \\
\midrule
\multicolumn{18}{@{}l}{\textit{GPT-5.5 Backend}} \\
\quad A (uniform) & 48 & 59.42 & 27.63
  & 58.3 & 64.7 & 54.2 & 59.63
  & 62.5 & 64.8 & 55.1 & 61.04
  & 54.9 & 58.9 & 56.90
  & 71.79 & 49.45 & 53.72 \\
\quad B (keyframes) & 48 & 58.44 & 26.14
  & 54.9 & \textbf{67.5} & 53.6 & 59.53
  & 62.0 & 62.4 & 53.4 & 59.52
  & 52.6 & 58.0 & 55.28
  & 70.82 & 48.47 & 52.63 \\
\quad C (full memory) & 6 & \textbf{71.46} & 42.95
  & \textbf{70.9} & 76.5 & 72.8 & \textbf{73.64}
  & 72.8 & \textbf{74.7} & \textbf{62.7} & \textbf{70.40}
  & \textbf{66.0} & 72.9 & 69.42
  & 82.01 & \textbf{62.97} & 68.05 \\
\rowcolor{sectionblue}
\quad D (agentic) & 6 & 71.14 & \textbf{43.14}
  & 70.2 & 75.2 & \textbf{73.9} & 73.27
  & \textbf{73.2} & 73.8 & 61.0 & 69.70
  & 64.5 & \textbf{74.9} & \textbf{69.68}
  & \textbf{82.20} & 62.23 & \textbf{68.64} \\
\midrule
\multicolumn{18}{@{}l}{\textit{Qwen3-VL-8B Backend}} \\
\quad Base (A) & 48 & 49.91 & 16.85
  & 50.9 & 54.1 & 48.2 & 51.42
  & 50.5 & 54.5 & 50.6 & 51.94
  & 40.7 & 49.0 & 44.80
  & 58.71 & 42.83 & 37.09 \\
\rowcolor{sectionblue}
\quad + \textsc{StrataStream} (D) & 6 & \textbf{61.13} & \textbf{27.63}
  & \textbf{65.8} & \textbf{62.1} & \textbf{62.0} & \textbf{63.23}
  & \textbf{66.3} & \textbf{65.9} & \textbf{52.7} & \textbf{62.06}
  & \textbf{54.6} & \textbf{58.5} & \textbf{56.56}
  & \textbf{71.26} & \textbf{52.98} & \textbf{52.73} \\
\bottomrule
\end{tabular}%
}
\end{table*}

\begin{table*}[h]
\centering
\caption{OVO-Bench modality ablation results (GPT-5.5). A: uniform 48-frame
sampling; B: keyframe selection; C: full memory injection; D: agentic on-demand
retrieval. Numbers follow the official macro protocol; row D is the final
configuration reported in Table~\ref{tab:ovo-main-results}.}
\label{tab:ovo-detail}
\scriptsize
\setlength{\tabcolsep}{2.1pt}
\renewcommand{\arraystretch}{1.04}
\resizebox{\textwidth}{!}{%
\begin{tabular}{@{}l c | c c c c c c c | c c c c | c c c c | c@{}}
\toprule
\multirow{2}{*}{\textbf{Method}} &
\multirow{2}{*}{\textbf{Frames}} &
\multicolumn{7}{c|}{\textbf{Real-Time Visual Perception}} &
\multicolumn{4}{c|}{\textbf{Backward Tracing}} &
\multicolumn{4}{c|}{\textbf{Forward Active Responding}} &
\multirow{2}{*}{\makecell{\textbf{Overall}\\\textbf{AVG.}}} \\
\cmidrule(lr){3-9}\cmidrule(lr){10-13}\cmidrule(lr){14-17}
& & OCR & ACR & ATR & STU & FPD & OJR & \textit{AVG.}
& EPM & ASI & HLD & \textit{AVG.}
& REC & SSR & CRR & \textit{AVG.}
& \\
\midrule
A (uniform) & 48 & 71.8 & 77.1 & 69.8 & 65.2 & 73.3 & 63.0 & 70.0
  & 60.6 & \textbf{87.8} & 24.9 & 57.8
  & \textbf{53.2} & 73.8 & 57.9 & 61.6 & 63.1 \\
B (keyframes) & 48 & 89.3 & 82.6 & 84.3 & 76.4 & 75.2 & 80.4 & 81.4
  & 66.7 & 81.0 & 26.9 & 58.2
  & 38.8 & \textbf{76.0} & 72.9 & \textbf{62.6} & 67.4 \\
C (full memory) & 5 & \textbf{94.0} & 86.2 & 84.5 & 80.3 & 76.2 & \textbf{85.9} & 84.5
  & 63.6 & 80.4 & 51.1 & 65.0
  & 29.6 & 72.5 & 73.8 & 58.6 & 69.4 \\
\rowcolor{sectionblue}
D (agentic) & 5 & \textbf{94.0} & \textbf{93.6} & \textbf{86.2} & \textbf{82.0} & \textbf{77.2} & 85.3 & \textbf{86.4}
  & \textbf{67.3} & 81.1 & \textbf{54.3} & \textbf{67.6}
  & 21.6 & 73.3 & \textbf{75.8} & 56.9 & \textbf{70.3} \\
\bottomrule
\end{tabular}%
}
\end{table*}

\paragraph{Effect of \texttt{observe}.}
Table~\ref{tab:observe-abl} isolates the \texttt{observe} tool within agentic
access (D). Adding it to recall-only access raises Overall from 68.4 to 70.3,
with the largest gain on Backward ($63.7\to67.6$). Retrieval is also robust to
the number of returned segments: among the 55 of 100 sampled Backward/Forward
questions that invoke \texttt{recall}, accuracy stays between 52.7\% and
56.4\% for top-$K$ from 3 to 10, and drops to 49.1\% and 50.9\% at $K{=}1$
and $K{=}15$.

\begin{table}[H]
\centering
\small
\setlength{\tabcolsep}{5pt}
\begin{tabular}{@{}l c c c c@{}}
\toprule
\textbf{Tools} & \textbf{RT} & \textbf{BWD} & \textbf{FWD} & \textbf{Overall} \\
\midrule
Recall only & 85.9 & 63.7 & 55.6 & 68.4 \\
\rowcolor{sectionblue}
Recall + Observe & \textbf{86.4} & \textbf{67.6} & \textbf{56.9} & \textbf{70.3} \\
\bottomrule
\end{tabular}
\caption{Effect of the \texttt{observe} tool on OVO-Bench (GPT-5.5).}
\label{tab:observe-abl}
\end{table}

\subsection{Full Benchmark Results}
\label{app:full-results}

\paragraph{StreamingBench.}
Table~\ref{tab:streamingbench-detail} reports per-task results on StreamingBench.
StrataMem improves on 8 of 10 real-time sub-tasks, with the largest gains on
Action Recognition (+11.6) and Spatial Understanding (+12.2). The notable
exceptions are Counting ($-25.4$) and Causal Reasoning ($-12.5$), consistent
with the counting degradation observed on OVO-Bench---both require dense
temporal sampling that event-level memory abstraction does not preserve.
\begin{table}[H]
\centering
\caption{StreamingBench real-time per-task results (GPT-5.5). RT-All is the
macro average over 10 sub-tasks.}
\label{tab:streamingbench-detail}
\scriptsize
\setlength{\tabcolsep}{2pt}
\renewcommand{\arraystretch}{1.05}
\begin{tabular}{@{}l c c c c c c c c c c c@{}}
\toprule
& OR & AR & ATR & SU & CNT & EU & CR & CS & TR & PR & \textbf{RT} \\
\midrule
Baseline
  & 82.8 & 69.1 & 84.3 & 68.7 & \textbf{70.0}
  & 77.0 & \textbf{85.2} & 87.7 & 83.5 & 75.9 & 78.4 \\
\rowcolor{sectionblue}
Ours
  & \textbf{87.5} & \textbf{80.7} & \textbf{87.9} & \textbf{80.9} & 44.6
  & \textbf{78.3} & 72.7 & \textbf{90.5} & \textbf{90.0} & \textbf{81.5} & \textbf{79.5} \\
\bottomrule
\end{tabular}
\end{table}

\subsection{Agent Routing and Memory Cost Across Benchmarks}
\label{app:routing}

Table~\ref{tab:routing-benchmarks} reports the agent's routing behavior and
per-question memory cost across all four benchmarks. The current window size
is set proportionally to each benchmark's average video duration: 3 frames for
StreamingBench (8.6\,min), 5 for OVO (2.8\,min), 6 for RTV-Bench (13.3\,min),
and 10 for LV-Bench (65.7\,min). Two patterns emerge. First, the escalation
rate tracks evidence distance rather than video length: OVO, with its
backward-tracing component, escalates 39.4\% of questions despite short videos,
while RTV-Bench and StreamingBench---both longer---escalate only 8.4\% and
13.9\% because their questions are predominantly about the current scene.
LV-Bench, whose questions span entire hours, escalates 89.7\%. Second, the
per-question memory cost remains modest even when escalation is high: on
LV-Bench the agent pulls back 30.0 equivalent frames per question on average,
expanding its effective context to $4\times$ the current window while touching
only 1.7\% of the full memory bank (343.8K tokens).

\begin{table}[H]
\centering
\caption{Agent routing and memory cost across benchmarks (GPT-5.5, D-mode).
Equiv.\ frames converts recall text tokens at 200 tokens/frame. Per-question
cost includes direct-answer questions (0 memory frames).}
\label{tab:routing-benchmarks}
\scriptsize
\setlength{\tabcolsep}{3pt}
\renewcommand{\arraystretch}{1.05}
\begin{tabular}{@{}l r r | r r | r r | r@{}}
\toprule
& & &
\multicolumn{2}{c|}{\textbf{Direct}} &
\multicolumn{2}{c|}{\textbf{Escalated}} &
\makecell{\textbf{Equiv.\ fr.}\\\textbf{/ question}} \\
\cmidrule(lr){4-5}\cmidrule(lr){6-7}
\textbf{Bench} & \textbf{Win.} & $n$ &
\textbf{Ratio} & \textbf{Acc.} &
\textbf{Ratio} & \textbf{Acc.} & \\
\midrule
OVO & 5f & 3,034 & 60.6 & 79.9 & 39.4 & 39.1 & 7.1 \\
SB & 3f & 2,655 & 86.1 & 86.3 & 13.9 & 54.2 & 0.2 \\
RTV & 6f & 4,608 & 91.6 & 71.5 & 8.4 & 67.1 & 1.4 \\
LV & 10f & 1,167 & 10.3 & 82.5 & 89.7 & 68.0 & 30.0 \\
\bottomrule
\end{tabular}
\end{table}

Table~\ref{tab:bank-detail} lists the composition of the memory bank behind
these costs (details of Fig.~\ref{fig:storage-policy}(b)). Storage grows
linearly with stream length, and each answer reads 3.8--10.7\% of the bank.
Building the memory is a one-time, query-independent cost: segmentation needs
one CLIP ViT-L/14 forward pass per sampled frame and no LLM call, and each
closed segment takes about 1.4 captioning and 1.5 embedding calls (13,704 and
14,346 in total for the 644 OVO videos, 46.45\,h).

\begin{table}[H]
\centering
\small
\setlength{\tabcolsep}{2.6pt}
\begin{tabular}{@{}l c c c c c c c@{}}
\toprule
& \textbf{Len.} & \textbf{Seg.} & \textbf{KF} & \textbf{KF} & \textbf{Cap.} & \textbf{Idx.} & \textbf{Util.\ (\%)} \\
\textbf{Bench.} & (min) & & & (K) & (K) & (K) & F / T / all \\
\midrule
OVO & 2.76 & 14.8 & 121.5 & 24.3 & 8.4 & 0.5 & 5.6 / 4.9 / 10.5 \\
SB & 8.64 & 27.0 & 217.8 & 43.6 & 3.7 & 0.8 & 2.5 / 1.7 / 4.2 \\
RTV & 13.25 & 39.3 & 340.3 & 68.1 & 24.0 & 1.5 & 2.5 / 8.1 / 10.7 \\
LV & 65.71 & 131.5 & 1324.5 & 264.9 & 73.8 & 5.1 & 0.8 / 3.0 / 3.8 \\
\bottomrule
\end{tabular}
\caption{Memory bank per average video on OVO-Bench, StreamingBench (SB),
RTV-Bench, and LV-Bench (details of Fig.~\ref{fig:storage-policy}(b)): video length, segments, keyframes, and stored
token-equivalents for keyframes (KF, 200 tokens each), captions (Cap.), and the
index (Idx.). Util.\ is the share of the bank read per answer, split into frame
(F) and text (T) tokens.}
\label{tab:bank-detail}
\end{table}

\paragraph{Implementation details.}
Unless otherwise specified, we use the shared configuration summarized in
Table~\ref{tab:impl-details}. Memory is constructed online using adaptive
temporal segmentation. 

\begin{table}[H]
\centering
\caption{\textbf{Implementation details.}}
\label{tab:impl-details}
\scriptsize
\setlength{\tabcolsep}{3.2pt}
\renewcommand{\arraystretch}{1.04}
\begin{tabularx}{\columnwidth}{@{}l c X c@{}}
\toprule
\textbf{Parameter} & \textbf{Symbol} & \textbf{Value} & \textbf{Fixed} \\
\midrule

\rowcolor{sectiongray}
\multicolumn{4}{c}{\textbf{Memory construction}} \\
Visual encoder
    & -- & CLIP ViT-L/14 (frozen) & \cmark \\
Store threshold
    & $\tau_{\mathrm{low}}$ & $0.05$ & $^{\S}$ \\
Trigger floor
    & $\tau_{\mathrm{min}}$ & $0.12$ & $^{\S}$ \\
Adaptive quantile
    & $p$ & $0.90$ & \cmark \\
Rolling buffer
    & $M$ & $64$ frames (warmup: $16$) & \cmark \\
Segment duration
    & -- & $3$--$30$\,s & $^{\S}$ \\
Keyframes/segment
    & $m_i$ & $3/7/10$ for ${<}5/{<}15/{\geq}15$\,s & \cmark \\
Keyframe selection
    & -- & Maximum visual change & \cmark \\
Initialization
    & -- & Empty bank; first frame opens segment & \cmark \\
Update frequency
    & -- & Once per sampled frame & \cmark \\

\midrule
\rowcolor{sectiongray}
\multicolumn{4}{c}{\textbf{Current window}} \\
Buffer size
    & $B$ & $5$ frames$^{\ddagger}$ & \xmark \\
Sampling rate
    & -- & $1$\,fps$^{\ddagger}$ & \xmark \\

\midrule
\rowcolor{sectiongray}
\multicolumn{4}{c}{\textbf{Retrieval and agent}} \\
Retrieval embedding
    & -- & \texttt{text-embedding-3-large} & \cmark \\
Retrieved segments
    & top-$K$ & $5$ & \cmark \\
Maximum tool rounds
    & -- & $5$ & \cmark \\
Tool set
    & -- & \texttt{recall}/\texttt{observe}/\texttt{finish} & \cmark \\

\bottomrule
\end{tabularx}
\end{table}

\end{document}